%% file: main.tex
\documentclass{article} 
\usepackage{iclr2027_conference,times}

\usepackage{hyperref}
\hypersetup{hidelinks}
\usepackage{url}

\usepackage{microtype}
\usepackage{graphicx}
\usepackage{subfigure}
\usepackage{booktabs}
\usepackage{enumerate}

\usepackage{tikz}

\usepackage{amsmath}
\usepackage{bm}
\usepackage{empheq}
\usepackage{array}
\usepackage{multicol}
\usepackage{multirow}
\usepackage{placeins}
\usepackage{wrapfig}
\PassOptionsToPackage{table}{xcolor}
\usepackage{tcolorbox}
\usepackage[table]{xcolor}
\usepackage[ruled,algo2e]{algorithm2e}

\usepackage{amssymb}
\usepackage{mathtools}
\usepackage{amsthm}
\usepackage{mathrsfs}
\usepackage{xspace}
\input{notations}

\renewcommand{\cite}{\citep}

\title{LapTop: Reviving Laplacian Regularized Kernel Models for Large-Scale Graph Learning}

\author{Junhong Zhang \\
College of Computer Science and Software Engineering, Shenzhen University \\
Shenzhen, 518060, China \\
\texttt{apple\_zjh@163.com} \\
\And
Zhihui Lai\textsuperscript{\dag} \\
College of Computer Science and Software Engineering, Shenzhen University \\
Guangdong Provincial Key Laboratory of Intelligent Information Processing \\
Shenzhen, 518060, China \\
\texttt{lai\_zhi\_hui@163.com}
\And
Richard Yi Da Xu\textsuperscript{*} \\
Department of Mathematics \\
Hong Kong Baptist University \\
\texttt{xuyida@hkbu.edu.hk}
}

\iclrfinalcopy 

\theoremstyle{plain}
\newtheorem{theorem}{Theorem}[section]

\newtheorem{example}[theorem]{Example}

\theoremstyle{definition}

\theoremstyle{remark}
\newtheorem{remark}[theorem]{Remark}

\begin{document}

\maketitle

\begingroup
\renewcommand{\thefootnote}{\fnsymbol{footnote}}
\footnotetext[1]{Partially supported by the Research Grants Council (RGC) General Research Fund (GRF), Project No.~12300322.}
\footnotetext[2]{Corresponding author.}
\endgroup
\setcounter{footnote}{0}

\lhead{Preprint}

\begin{abstract}
  \input{src/0_abs}

\end{abstract}

\input{src/1_intro}
\input{src/2_prel}
\input{src/3_method}
\input{src/5_exp}
\input{src/6_concl}

\section*{Reproducibility statement}
To support reproducibility, we point to the following parts of the paper rather than restating experimental details here.
The ADMM formulation, the $\bfu$- and $\bfalpha$-subproblems, and the complexity analysis are given in Section~\ref{sec:method};
the full training procedure is stated in Algorithm~\ref{alg:laptop},
with Newton-TCG and APGD details in Appendices~\ref{app:sec:newton} and~\ref{app:sec:apgd}
and proximal operators in Appendix~\ref{app:sec:prox}.
Dataset statistics and processing, kernels, and implementation notes appear in Appendix~\ref{app:sec:exp_details},
the inductive protocol in Appendix~\ref{app:sec:inductive},
and the {hyperparameter selection procedure}, selected configurations, random seeds, and baseline settings in Appendix~\ref{app:sec:baselines} and Table~\ref{app:tab:para}.
Implementation details and the planned code release are described in Appendix~\ref{app:sec:exp_details}.

\section*{AI use statement}
In this work, we used generative AI tools to help draft the written interpretation of experimental results.
We have not used generative AI tools to generate synthetic datasets, develop theoretical models or conceptual frameworks, formulate mathematical claims, provide ingredients for or assist in writing proofs, propose or refine scientific hypotheses, design the research methodology or experiments, implement the proposed method, translate the manuscript, or clean and reformat datasets;
qualitative or thematic data analysis is not applicable to this work.
Additionally, we used generative AI tools (coding assistants) to draft and edit manuscript text for readability, to typeset tables and layout, to write and revise plotting scripts and scientific figures, to brainstorm wording and section structure, and to assist with literature lookup and reference formatting.
All algorithms, experimental runs, numerical results, and scientific claims were produced and verified by the authors.
LLM-assisted prose was checked against the reported tables and the cited literature; plotting code was executed and the resulting figures were inspected by the authors.
We have reviewed all AI-assisted work.
We take responsibility for the final content of this work, including text, claims, and artifacts produced with the aid of generative AI.



\bibliography{ref}
\bibliographystyle{iclr2027_conference}

\clearpage
\appendix
\begin{center}
    \huge \textbf{Appendix}
\end{center}
\input{src/appendix}

\section*{Impact Statement}
This work revisits and revitalizes Laplacian Regularized Kernel Methods (\lapkm), the regularizer-side paradigm that has been overlooked in the era of deep graph learning.
By resolving the long-standing computational bottlenecks and numerical instability,
the proposed \myname framework successfully scales classical kernel methods to millions of nodes without low-rank kernel approximations.
This suggests that the scalability limit of kernel methods was not a theoretical bound but an optimization challenge,
which we have overcome via our ADMM-based decoupling strategy.
Empirically, it demonstrates promising performance matching GNNs on million-scale datasets,
providing a strong alternative to deep models for large-scale graph learning tasks.
This may encourage the community to re-examine the potential of theoretically grounded shallow models,
fostering a synergistic research ecosystem where classical regularization theory complements and co-evolves with deep representation learning.

\end{document}

%% file: notations.tex
\usepackage{amsthm}
\usepackage{amssymb}
\usepackage{bm}

\newcommand{\lapkm}{LapKM\xspace}
\newcommand{\myname}{\textsc{LapTop}\xspace}

\definecolor{salmon}{RGB}{255, 185, 185} 
\definecolor{apricot}{RGB}{255, 225, 185} 
\definecolor{cream}{RGB}{255, 255, 190} 

\newcommand{\first}[1]{\cellcolor{salmon}\textbf{#1}}
\newcommand{\second}[1]{\cellcolor{apricot}\textbf{#1}}
\newcommand{\third}[1]{\cellcolor{cream}#1} 

\newcommand{\good}[1]{\textcolor[rgb]{0.047,0.639,0.255}{\textbf{#1}}}
\newcommand{\bad}[1]{\textcolor[rgb]{0.75,0.05,0.05}{\textbf{#1}}}

\newcommand{\calB}{{\mathcal B}}

\newcommand{\calH}{{\mathcal H}}
\newcommand{\calI}{{\mathcal I}}
\newcommand{\calJ}{{\mathcal J}}
\newcommand{\calK}{{\mathcal K}}

\newcommand{\calM}{{\mathcal M}}

\newcommand{\calX}{{\mathcal X}}
\newcommand{\calY}{{\mathcal Y}}

\newcommand{\bfa}{{\bm a}}
\newcommand{\bfb}{{\bm b}}

\newcommand{\e}{{\bm e}}

\newcommand{\g}{{\bm g}}

\newcommand{\p}{{\bm p}}
\newcommand{\q}{{\bm q}}
\newcommand{\bfr}{{\bm r}}
\newcommand{\s}{{\bm s}}

\newcommand{\bfu}{{\bm u}}
\newcommand{\bfv}{{\bm v}}

\newcommand{\x}{{\bm x}}
\newcommand{\y}{{\bm y}}
\newcommand{\z}{{\bm z}}

\newcommand{\A}{{\bm A}}
\newcommand{\B}{{\bm B}}

\newcommand{\D}{{\bm D}}

\newcommand{\bfI}{{\bm I}}
\newcommand{\J}{{\bm J}}
\newcommand{\K}{{\bm K}}
\newcommand{\bfL}{{\bm L}}

\newcommand{\Q}{{\bm Q}}

\newcommand{\Y}{{\bm Y}}

\newcommand{\bbR}{{\mathbb R}}

\newcommand{\bfalpha}{{\bm\alpha}}
\newcommand{\bflambda}{{\bm\lambda}}
\newcommand{\bfbeta}{{\bm\beta}}

\newcommand{\T}{\top}               

\DeclareMathOperator*{\argmin}{argmin}
\DeclareMathOperator*{\argmax}{argmax}

\DeclareMathOperator{\sto}{\textit{s.t. }}
\DeclareMathOperator{\prox}{\mathsf{prox}}

%% file: src/0_abs.tex
Graph-based semi-supervised learning (SSL) leverages the relational structure among samples to exploit both labeled and unlabeled data.
Existing approaches differ in where the graph enters the learning problem.
Among them, Laplacian Regularized Kernel Methods (\lapkm{s}), which inject the graph as a regularizer on the predictor, are renowned for rigorous theory,
yet have been overlooked for a long time due to the scalability bottleneck.
This paper argues that the long-standing stagnation of \lapkm{s} arises from an \emph{optimization} gap rather than a model deficiency:
the coupling of the kernel matrix and the graph Laplacian induces prohibitive computation and numerical instability.
We propose \myname, a \underline{T}ractable \underline{op}timization scheme for large-scale \underline{Lap}KM,
which reformulates \lapkm via a tailored Alternating Direction Method of Multipliers (ADMM)
and decouples it into two well-structured subproblems, i.e., graph Laplacian label smoothing and kernel ridge regression.
Together with a memory-efficient block coordinate descent solver,
\myname trains \emph{exact} kernel models on million-node graphs using a single consumer-grade GPU,
and supports more diverse loss functions than the existing \lapkm{s}.
Across six large-scale benchmarks, \myname substantially outperforms existing \lapkm solvers and ranks among the top three methods on every dataset when evaluated against graph neural networks, graph Transformers, and two-stage smoothing.
On Products, it uses only $10.1$ GB of memory, which is below the $12.3$ GB used by tuned GraphSAGE and less than half the $22.1$ GB required by Polynormer.
Our results call for a re-examination of \lapkm{s} as a principled complement to deep graph learning.



%% file: src/1_intro.tex
\section{Introduction}\label{sec:intro}
Graph-based semi-supervised learning (SSL) leverages the relational structure among samples to exploit both labeled and unlabeled data,
and has gained significant attention in applications such as social network analysis, recommendation systems, and biological network modeling \cite{WuComprehensive2021}.
As modern benchmarks grow to millions of nodes \cite{HuOpen2020},
scalability has become the key bottleneck of the field.
The dominant response has been an explosion of architectural designs,
from sampling-based graph neural networks \cite{hamilton2017inductive,ZengGraphSAINT2019} to scalable graph Transformers \cite{chen2023nagphormer}.
As the architectures grow ever richer, a contrarian question arises:
\emph{what is the minimal machinery required to exploit graph structure at scale?}

To answer this question, we first clarify where the graph can enter the learning pipeline.
In brief, existing approaches fall into three paradigms.
\begin{itemize}
    \item \emph{Label-side}: the graph defines a diffusion dynamics on the labels,
    and the prediction primarily relies on label propagation alone, without an explicit mapping from node features to labels.
    This paradigm is thus inherently transductive \cite{zhu2003semi,zhou2004learning}.
    \item \emph{Feature-side}: the graph is embedded into the feature learning process, or more precisely,
    into each layer of a neural network, enabling end-to-end transductive or inductive prediction.
    This path is popularized by \citet{kipf2017semi} as graph neural networks (GNNs) today.
    \item \emph{Regularizer-side}: the graph regularizes the predictor's smoothness over the manifold \cite{Belkin06a}.
    Laplacian regularized kernel models (\lapkm{s}) build upon this paradigm with kernel methods, and are natively inductive.
\end{itemize}
The three paradigms also differ in how much machinery they attach to the graph,
from no predictor at all to a graph-coupled deep architecture (Figure~\ref{fig:overview}).
However, the three paradigms have not developed equally.
GNNs dominate the current literature,
and the label-propagation research has also been revitalized recently \cite{CalderPoisson2020,HuangCombining2020}.
In contrast, \lapkm{s} have remained scarcely developed.
Despite the grounded theory \cite{Belkin06a}, they are still restricted to small-scale datasets  \cite{LiApproximate2019},
and their behavior on modern large-scale benchmarks remains unknown.
\emph{Is this stagnation a fundamental inferiority of the model?}

In this paper, we answer this question by showing that the bottleneck is computational rather than statistical.
We identify two challenges rooted in the \emph{coupling} of the kernel matrix $\K$ and the graph Laplacian $\bfL$ in the \lapkm objective:
(i) the coupled system requires $O(n^3)$ operations and $O(n^2)$ storage, and
(ii) the coupled system is ill-conditioned, making its inversion numerically unstable.
Moreover, a generic Nystr\"om subspace need not align with the graph-regularized solution and can therefore lose much of the graph gain (Section~\ref{sec:results}).
This observation motivates retaining the full representer expansion while removing the computational bottleneck.
In other words, the issue of \lapkm is an optimization gap.
Interestingly, the answer is as minimal as the question demands.
We propose \myname, a \underline{T}ractable \underline{op}timization framework for large-scale \underline{Lap}KM.
Our contributions are as follows:

\textbf{{Framework}}:
We identify the optimization gap and introduce a tailored Alternating Direction Method of Multipliers (ADMM) reformulation.
It decouples the objective into two well-structured subproblems,
a graph Laplacian label smoothing step and a kernel ridge regression (KRR) step,
both solved by memory-efficient solvers.
The design trains exact kernel models with $O(n+b^2)$ memory and supports diverse convex losses beyond the squared and hinge losses.

\textbf{Benchmark}: We provide, to our knowledge, the first benchmark of \lapkm{s} on modern large-scale graph datasets, with comparisons to two-stage smoothing methods and validation-selected GNNs.
\myname substantially outperforms existing \lapkm solvers and achieves competitive accuracy and memory efficiency on a single consumer-grade GPU.

\textbf{Implication}:
Our benchmark clarifies where full-expansion \lapkm{s} remain competitive on modern graph benchmarks and what computational costs they incur.
By making this evaluation possible on a single consumer-grade GPU while retaining the full representer expansion, \myname reconnects classical regularization theory with modern large-scale graph learning.

%% file: src/2_prel.tex
\section{Preliminary}
In this section, we present the frequent notations, the related work of graph-based SSL, and the problem settings of \lapkm.
\subsection{Notations}
Let the sample space and the label space be $\calX$ and $\calY$, respectively.
Denote $\calK(\cdot,\cdot):\calX\times\calX\mapsto\bbR$ a positive definite kernel function.
Let $\calH$ be the reproducing kernel Hilbert space (RKHS) induced by $\calK$, with endowed inner product $\langle\cdot,\cdot\rangle_{\calH}$
and norm $\|f\|_{\calH}:=\langle f,f \rangle_{\calH}^{1/2}$.
Then we have $f(\x)=\langle f,\calK(\x,\cdot)\rangle_{\calH}$ for any $f\in\calH$ and $\x\in\calX$ \cite{ScholkopfLearning1998}.
We use the notation $[n]:=\{1,2,\cdots,n\}$.
Let $\calI\subseteq[n]$ be an index and $\bfa\in\bbR^n$ be a vector,
we denote $\bfa_{\calI}$ the subvector of $\bfa$ indexed by $\calI$.
For a matrix $\A$, similarly, we use $\A_{\calI,\calJ}$ to indicate the submatrix indexed by $\calI$ and $\calJ$,
and $\A_{\calI,:}:=\A_{\calI,[n]}$.
\subsection{Related work}
\subsubsection{Graph-based SSL}
In graph-based SSL, connected nodes are often assumed to share similar labels.
We organize existing approaches by where the graph enters the learning pipeline.

\textbf{Label-side.}
Label diffusion predicts directly on observed nodes \cite{zhu2003semi,zhou2004learning}.
Poisson learning improves the sparse-label regime \cite{CalderPoisson2020,zhou2024variance}.
Correct and Smooth (C\&S) is a two-stage hybrid: it trains a feature-only base predictor and then applies label-side residual correction and prediction smoothing \cite{HuangCombining2020}.
These methods use graph propagation at prediction time and are thus transductive.

\textbf{Feature-side.}
GNNs embed graph operators into learned representations \cite{kipf2017semi}.
Sampling enables large-graph training \cite{hamilton2017inductive,ZengGraphSAINT2019}, and graph Transformers provide linear-complexity variants for million-node graphs \cite{YingTransformers2021,Nodeformer,chen2023nagphormer,DiFFormer,deng2024polynormer}.
Decoupled architectures separate feature transformation from propagation \cite{WuSimplifying2019,GasteigerPredict2018}, and carefully tuned classic GNNs remain strong baselines \cite{luo2024classic}.
Optimization-based interpretations further connect GNN layers with iterative graph algorithms \cite{ZhuInterpreting2021,YangGraph2021,yang2025implicit}.
In each case, the graph forms part of the predictor and is required when embedding new nodes.

\textbf{Regularizer-side.}
Manifold regularization instead penalizes predictor variation over the graph \cite{Belkin06a}.
The representer theorem yields a pure kernel expansion, enabling convex optimization and \emph{graph-free} inductive prediction.
This property distinguishes \lapkm{s} from GNNs.
However, classical LapSVM and LapRLS solvers involve expensive matrix systems \cite{ZhangLargeScale2016,MelacciLaplacian2011}.
Nystr\"om preconditioned CG improves scalability but retains substantial approximation and preconditioner storage costs \cite{LiApproximate2019}.
Our framework addresses these costs while supporting diverse losses.
\begin{figure}[t]
    \centering
    \includegraphics[width=\textwidth]{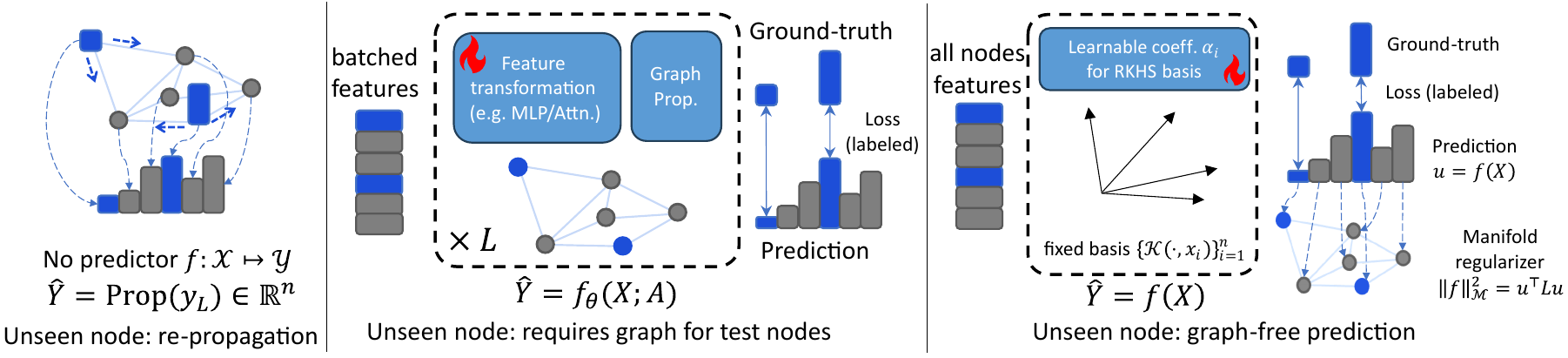}
    \caption{Three paradigms of graph-based SSL. Left: label-side methods (e.g., Laplacian Learning), middle: feature-side methods (e.g., GNNs), right: regularizer-side methods (e.g., LapKMs).}
    \label{fig:overview}
\end{figure}

\subsubsection{Large-scale kernel methods}
Nystr\"om approximation and random features reduce kernel computation through low-rank representations \cite{WilliamsUsing2000a,RahimiRandom2007a}.
EigenPro and FALKON accelerate kernel regression with preconditioning, but large landmark sets require substantial storage \cite{MaDiving2017,MaKernel2019,RudiFALKON2017}.
Projection and block coordinate solvers reduce this memory burden \cite{AbedsoltanLarge2023,AbedsoltanFast2025,RathoreHave2024a,ZhangJoker2025}.
LapKM adds a manifold regularizer beyond standard kernel learning, introducing the coupled computation addressed in Section~\ref{sec:motivation}.
In this paper, we present a concise ADMM framework that addresses these challenges without storing the full kernel matrix.

\subsection{Laplacian regularized kernel models (\lapkm)}
Consider a partially labeled training dataset $\{(\x_i,y_i)\}_{i=1}^l\cup\{\x_i\}_{i={l+1}}^{n}$,
where $\x_i\in\calX$ is the $i$-th sample $(i\in[n])$, and $y_i\in\calY$ is the label for $\x_i, i\in[l]$.
Denote $\A\in\{0,1\}^{n\times n}$ the adjacency matrix illustrating the undirected graph relationship of data, where $A_{ij}=1$ indicates the edge connection between $\x_i$ and $\x_j$,
and $\D$ the degree matrix with $D_{ii}=\sum_{j=1}^nA_{ij}$.
Let $\xi_y(\cdot)$ be a convex loss with $y\in\calY$ as ground-truth,
and $f(\cdot)$ be the predictor to be learned.
\lapkm incorporates the graph structure into the learning process by a manifold regularization encouraging smoothness of the learned function over the graph.
The optimization problem for \lapkm is:
\begin{equation}
    \min_{f\in{\cal H}}
    \frac12\|f\|_{\cal H}^2
    + \frac{c_M}{2}\|f\|_{\calM}^2
    + c_L\sum_{i=1}^l\xi_{y_i}(f(\x_i)), \quad
    \|f\|_{\calM}^2 := \frac12\sum_{i,j}\left(\frac{f(\x_i)}{\sqrt{D_{ii}}}-\frac{f(\x_j)}{\sqrt{D_{jj}}}\right)^2A_{ij}.\label{eq:lapkm}
\end{equation}
Here, $\|f\|_{\calM}^2$ is the manifold regularization term indicating the smoothness of $f$ on the graph and is defined as the normalized Dirichlet energy that penalizes the discrepancies of predictions between connected nodes.
In this case, $\|f\|_{\calM}^2=\bfu^\top\bfL\bfu$ with $\bfu := [f(\x_1),\cdots,f(\x_{n})]^\top$,
and $\bfL := \bfI-\D^{-1/2}\A\D^{-1/2}$ being the normalized Laplacian \cite{Belkin06a}.
Using Representer Theorem \cite{Belkin06a},
the optimal predictor is expressed as the linear combination of $\{\calK(\x_i,\cdot)\}_{i=1}^n$,
and thus \eqref{eq:lapkm} is equivalently reduced to an $n$-dimensional optimization problem.
Specifically, the desired predictor is expressed as:
\begin{equation}
    f(\x) = \sum_{i=1}^n\alpha^\star_i {\cal K}(\x_i,\x),\quad\text{where}\quad
    \bfalpha^\star = \argmin_{\bfalpha\in\mathbb R^n}
    \frac12\bfalpha^\top\K\bfalpha
    + \frac{c_M}2\bfalpha^\top\K\bfL\K\bfalpha
    + \xi_\y(\K\bfalpha),\label{eq:lapkm_alpha}
\end{equation}
where $\xi_\y(\bfu) := c_L\sum_{i=1}^l\xi_{y_i}(u_i)$,
and $\K\in\bbR^{n\times n}$ is the kernel matrix with $K_{ij} = \calK(\x_i,\x_j)$.
LapRLS and LapSVM are two well-known \lapkm{s} in \cite{Belkin06a}.
\begin{example}\label{example:laprls}
    LapRLS applies the squared loss $\xi_y(u) = (u-y)^2/2$ yielding the optimal solution:
    \begin{equation}
        \bfalpha^\star = c_L\left(\bfI+c_L\J\K+c_M\bfL\K\right)^{-1}\J\y. \label{eq:linsys_laprls}
    \end{equation}
    where $\J\in\bbR^{n\times n}$ is a diagonal matrix with $J_{ii}=1$ if $\x_i$ is labeled and $J_{ii}=0$ otherwise,
    and $\y\in\bbR^n$ is zero-padded on the unlabeled samples.
\end{example}

\begin{example}\label{example:lapsvm}
    LapSVM corresponds to the hinge loss $\xi_y(u) = \max\{0,1-yu\}$, where $y\in\{-1,1\}$.
    The solution is given by:
    \begin{equation}
        \bfalpha^\star = \Q\J\bfbeta^\star,~~
        \bfbeta^\star = \argmin_{0\leq y_i\beta_i\leq c_L, i\in[l]}
        \frac12\bfbeta^\top\J\K\Q\J\bfbeta - \bfbeta^\top \y, \quad \Q = \left(\bfI+c_M\bfL\K\right)^{-1},\label{eq:quadprog_lapsvm}
    \end{equation}
    where $\J$ and $\y$ follow the definitions in Example~\ref{example:laprls}.
\end{example}




%% file: src/3_method.tex
\section{\myname}\label{sec:method}
In this section, we first identify the challenges of applying \lapkm to large-scale datasets,
which motivates the proposed \myname framework and the ADMM optimization.
Then, we present the efficient solvers of the two key subproblems in \myname, 
and analyze its computational costs.

\subsection{Motivation: why has \lapkm fallen behind?} \label{sec:motivation}
LapRLS and LapSVM are the two classical LapKMs.
However, their applications are limited in small datasets \cite{LiApproximate2019}.
We argue that this stagnation stems from an \emph{optimization} gap rather than a model deficiency.
Specifically, we identify {two critical reasons} why \lapkm fails to scale up.

{\textbf{Expensive computation.}}
The inverses in \eqref{eq:linsys_laprls} and \eqref{eq:quadprog_lapsvm} cost $O(n^3)$ operations and thus are not suitable for the large-scale dataset.
More importantly, unlike the vanilla kernel methods that only require computing $\K\bfv$ on-the-fly,
\eqref{eq:quadprog_lapsvm} requires $O(n^2)$ space to store $\Q$ to avoid repeated computing the inverse,
which becomes expensive when $n$ is large.

\textbf{Numerical instability.}
The kernel matrix $\K$ typically exhibits a rapid spectral decay,
e.g., $\sigma_k=O(k^{-d/2})$ for NTK on the $d$-dimensional sphere \cite{GeifmanSimilarity2020}
and $\sigma_k=O(\exp(-ck^{1/d}))$ for the Gaussian kernel \cite{MinhMercers2006},
leading to an extremely high condition number $\mathsf{cond}(\K) := \sigma_{1}/\sigma_{n}$.
The ill-conditioning is inherited and often aggravated by $\bfL\K$,
making the inverses in \eqref{eq:linsys_laprls} and \eqref{eq:quadprog_lapsvm} numerically unstable for large $n$.
In addition, $\bfL\K$ is not symmetric positive definite,
so efficient solvers designed for definite systems (e.g., CG) may be inapplicable,
and merely adding identity regularization may be insufficient to stabilize the inversion.

Previously, \citet{LiApproximate2019} scales up LapRLS via Nystr\"om approximation and preconditioned CG,
obtaining remarkable results on datasets with $n$ up to $10^5$.
However, its preconditioner requires $O(s^2)$ space with $s$ the number of Nystr\"om landmarks,
which becomes a bottleneck to increase $s$ for a good approximation \cite{AbedsoltanLarge2023,ZhangJoker2025}.
More importantly, a generic landmark subspace need not align with the graph-regularized solution.
Our experiments show that this mismatch can substantially reduce the graph gain (Section~\ref{sec:results}), motivating the full representer expansion.

In essence, the reason behind the above challenges is the coupling of graph Laplacian $\bfL$ and kernel matrix $\K$.
Hence, the key to scaling up \lapkm is to decouple the two components during optimization.
\textbf{First, to ensure numerical stability,}
we leverage a compact ADMM reformulation strategy,
thus solving two well-structured subproblems separately.
As shown in the following sections,
this strategy further allows for diverse loss functions beyond LapRLS and LapSVM.
\textbf{Second, to mitigate expensive computation,}
we employ a memory-efficient Block Coordinate Descent (BCD) solver for the kernel subproblem,
retaining the full representer expansion without storing the full kernel matrix.

\subsection{Optimization: an ADMM framework}
ADMM \cite{StephenDistributed2011} is a standard solver to split a difficult optimization problem into easier subproblems.
Despite its simplicity, it is an elegant solution to alleviate the computational and numerical challenges in \lapkm.
First, with an auxiliary variable,
we reformulate problem \eqref{eq:lapkm_alpha} as:
\begin{equation}
    \min_{\bfalpha, \bfu}
    \frac12\bfalpha^\top\K\bfalpha
    + \frac{c_M}{2}\bfu^\top\bfL\bfu
    + \xi_{\y}(\bfu),~~\sto\bm{u}=\bm{K\alpha},
\end{equation}
Then the augmented Lagrangian function is defined as:
\begin{align}
    \mathsf{L}_\rho(\bm{\alpha}, \bm{u}, \bflambda)
     &:=\frac12\bfalpha^\top\K\bfalpha
     + \frac{c_M}{2}\bfu^\top\bfL\bfu \notag
     + \xi_\y(\bfu)
     + \bflambda^\top(\bfu-\K\bfalpha) + \frac{\rho}{2}\|\bfu-\K\bfalpha\|^2.
\end{align}
A standard ADMM generates a sequence $\{(\bfu_k,\bfalpha_k,\bflambda_k)\}$ via the following iteration: 
\begin{subequations}\label{eq:admm_steps}
\begin{align}
    \bfu_{k+1}    \label{eq:u_step}
    &=\argmin_{\bfu} {\sf L}_\rho (\bfalpha_k, \bfu, \bflambda_{k}),\\
    \bfalpha_{k+1}  \label{eq:alpha_step}
    &=\argmin_{\bfalpha} {\sf L}_\rho (\bfalpha, \bfu_{k+1}, \bflambda_{k}),\\
    \bflambda_{k+1}  \label{eq:lambda_step}
    &=\bflambda_{k} + \rho(\bfu_{k+1} - \K\bfalpha_{k+1}).
\end{align}
\end{subequations}
The optimization in \lapkm is decoupled into two easier subproblems \eqref{eq:u_step} and \eqref{eq:alpha_step},
which can be formulated as \textbf{graph Laplacian label smoothing} and \textbf{KRR}, respectively, as shown in the following analysis.
Therefore, \myname can be seen as performing label smoothing and model fitting alternately.
In the sequel, we elucidate on these optimization steps.

\input{src/3_1_method_u}

\subsection{$\alpha$-step: KRR subproblem}
Let $\q_k := \bfu_{k+1}+\bflambda_k/\rho$, and with some algebra, \eqref{eq:alpha_step} can be rewritten as:
\begin{equation}
    \min_{\bfalpha}\frac12\bfalpha^\top\K\bfalpha
    + \frac{\rho}{2}\left\|\K\bfalpha - \q_k\right\|^2,\label{eq:alpha_subproblem}
\end{equation}
It can be seen that \eqref{eq:alpha_subproblem} resembles the KRR problem \cite{ScholkopfLearning1998} with labels $\q_k$ and regularization level $\rho^{-1}$.
We can write its first-order optimality condition as:
\begin{equation}
    (\K+\bfI/\rho)\bfalpha_{k+1}=\q_k.\label{eq:linsys_alpha}
\end{equation}
For convenience, the discussion below omits the subscription $k$.
Unlike \eqref{eq:u_step_prob} with sparse Hessian,
\eqref{eq:linsys_alpha} is usually dense and more ill-conditioned.
Thus, CG becomes inefficient from two aspects.
\emph{Computationally}, each CG iteration requires $O(n^2)$ operations, which is prohibitive for large $n$.
\emph{Numerically}, preconditioning can alleviate the ill-conditioning of the large system and accelerate CG,
but it requires extra computational and memory overhead \cite{FrangellaRandomized2023,EpperlyEmbrace2025}.

Block coordinate descent (BCD) has recently emerged as a memory-efficient solver for large-scale kernel methods \cite{RathoreHave2024a,ZhangJoker2025},
which enjoys cheap per-iteration cost and exploits modern parallel computing hardware.
Let $b$ be the block size.
The full index set is partitioned into disjoint blocks of size $b$:
$[n]=\bigcup_{j=1}^{\lceil n/b\rceil}\calB_{j}$,
In each iteration,
we pick a block $\calB\in\{\calB_j\}_{j=1}^{\lceil n/b\rceil}$ and update the coordinates $\bfalpha_{\calB}$ while fixing others.
Let the current iterate $\bfalpha_{\cal B}$ be updated to $\bfalpha_{\cal B}+\s^\star$,
where $\s^\star$ is the exact block minimizer given by the block normal equation
$(\K_{\calB,\calB}+\bfI/\rho)\s=\e_{\calB}$
with the block residual $\e_{\calB}:=\q_{\calB}-\K_{\calB,:}\bfalpha-\bfalpha_{\calB}/\rho$.
The block update thus reads:
\begin{equation}
    \bfalpha_{\calB}\gets\bfalpha_{\calB} + (\K_{\calB,\calB}+\bfI/\rho)^{-1}\e_{\calB}.
    \label{eq:block_update}
\end{equation}
In this way, we transform the large-scale problem \eqref{eq:linsys_alpha}
into a series of small-scale linear systems with size $b$.
To further avoid $O(b^3)$ costs of matrix inverse in \eqref{eq:block_update},
we apply truncated CG to solve this block system inexactly.
\emph{Computationally}, the complexity is reduced to $O(b^2)$, and truncation avoids over-solving.
\emph{Numerically}, the block system has a condition number no larger than that of the full system,
improving the stability of the small TCG solve and allowing us to apply it without a separate preconditioner.
See Appendix~\ref{app:sec:newton} for more details.

Note that \citet{RathoreHave2024a} also leverages BCD to solve KRR \eqref{eq:alpha_subproblem}.
They apply Nystr\"om method to approximately solve the block-wise linear system \eqref{eq:block_update} and adaptively tuned step size,
which yields additional computation.
In contrast, our TCG solver is more straightforward and can also ensure proper step size via truncation,
making the proposed BCD more efficient and easier to implement.

\subsection{Computational Complexity Analysis}
Under standard closed, proper, convex objectives and the existence of a saddle point, exact ADMM converges \cite{StephenDistributed2011,lin2022alternating}.
For inexact ADMM, convergence can be established when the sequence of subproblem solution errors is summable \cite{EcksteinBertsekas1992}.
In practice, \myname uses finite inner budgets, and we assess these budgets using objective and residual trajectories (Section~\ref{sec:results}).

There are two scenarios in $\bfu$-step.
The Newton and APGD schemes cost $O(T_{\mathsf{NT}}T_{\mathsf{CG}}(n+E))$ and $O(T_{\mathsf{APGD}}(n+E))$, respectively,
where $T_{\mathsf{NT}}, T_{\mathsf{APGD}}, T_{\mathsf{CG}}$ are the numbers of Newton, APGD and inner TCG iterations,
and $E$ is the number of edges.
The strong convexity of \eqref{eq:u_step_prob} ensures linear convergence of both solvers:
the inexact Newton method converges super-linearly under standard forcing-sequence conditions \cite{GalliStudy2022a},
while APGD achieves accelerated convergence with adaptive restart or suitable momentum \cite{LinAccelerated2020}.
Generally, $T_{\mathsf{NT}}\ll T_{\mathsf{APGD}}$ for the same precision level.
Nevertheless, the second-order information is not mandatory for the APGD,
making it more versatile than Newton's method.

For the $\bfalpha$-step,
BCD is applied to the quadratic potential $\phi(\bfalpha):=\frac12\bfalpha^\T(\K+\bfI/\rho)\bfalpha-\q_k^\top\bfalpha$,
whose stationarity condition matches \eqref{eq:linsys_alpha}.
Each block update costs $O(nb + T_{\mathsf{CG}}b^2)$ operations and requires $O(b^2)$ block storage,
significantly lower than the $O(n^2)$ space required by conventional \lapkm.
Larger blocks provide more parallelism but increase memory and per-block cost.
The penalty $\rho$ also trades off the two subproblems:
it strengthens the quadratic term in the $u$-step but weakens the ridge $I/\rho$ in the $\alpha$-step, making the latter more difficult.
A complexity comparison of \myname and other \lapkm{s} is shown in Table~\ref{tab:compl} in Appendix~\ref{app:sec:solver}.

%% file: src/3_1_method_u.tex
\subsubsection{\texorpdfstring{$\bfu$-step}{u-step}: Graph Laplacian Label smoothing}
In this step, we optimize \eqref{eq:u_step}, i.e.,
\begin{equation}
    \min_{\bfu}\frac{c_M}{2}\bfu^\T\bfL\bfu + \xi_\y(\bfu) + \frac{\rho}{2}\left\|\bfu-\K\bfalpha^{k}+\frac{\bflambda^{k}} {\rho}\right\|^2,\label{eq:u_step_prob}
\end{equation}
Intuitively, $\bfu$ can be interpreted as the smoothed labels of all data points,
where the labeled parts tend to fit the observed labels via minimizing $\xi_\y(\bfu)$,
and the unlabeled parts are refined via minimizing the manifold regularization.
Moreover,
the loss function is decoupled from the model parameters $\bfalpha$ in this step,
which enables us to handle various loss functions flexibly.
\begin{remark}[Label propagation as the first iterate of \myname]\label{rem:lp_first_iter}
The $\bfu$-step recovers classical label propagation as its first iterate.
Specifically, initializing $\bfalpha_0=\bm0$, $\bflambda_0=\bm0$ and adopting the squared loss,
\eqref{eq:u_step_prob} becomes a quadratic problem whose normal equation reads $(c_M\bfL + c_L\J + \rho\bfI)\,\bfu = c_L\J\y$, which coincides with the stationary system of label propagation \cite{zhou2004learning} up to the ridge term $\rho\bfI$,
and Poisson learning \cite{CalderPoisson2020} corresponds to the same system with a reweighted source term.
Hence, label propagation can be regarded as the first iteration of \myname, and
the subsequent ADMM iterations close the loop between the graph-smoothed labels and the kernel predictor.
\end{remark}
In sharp contrast to the coupled operator $\bfL\K$ in \eqref{eq:linsys_laprls},
the Hessian of \eqref{eq:u_step_prob} is $\rho\bfI+c_M\bfL+\nabla^2\xi_\y(\bfu)$,
which is sparse and symmetric positive definite.
The $\rho\bfI$ term also provides strong convexity, making the subproblem easier to solve than the original coupled system.
We therefore solve \eqref{eq:u_step_prob} by two off-the-shelf schemes chosen according to the loss property:
for twice-differentiable losses (e.g., squared and Logistic losses),
an inexact Newton method whose Newton system is solved by truncated CG with a ratio-based stopping rule \cite{EisenstatChoosing1996},
where the sparsity of $\bfL$ and the diagonality of $\nabla^2\xi_\y$ yield cheap matrix-vector products;
for prox-friendly losses (e.g., hinge and squared hinge losses),
Accelerated Proximal Gradient Descent (APGD) with element-wise closed-form proximal operators.
Both schemes cost $O(n+E)$ per iteration with $E$ the number of edges.
Note that APGD and Newton are classic and standard solvers, so we leave the details to Appendix~\ref{app:sec:solver}.

%% file: src/5_exp.tex
\renewcommand{\arraystretch}{1.05}
\begin{table*}[t]
\centering
\caption{Large-scale node classification benchmark results.
The top three results are highlighted with the \colorbox{salmon}{\textbf{first}}, \colorbox{apricot}{\textbf{second}}, and \colorbox{cream}{third} place, respectively.
The timeout is 24 hours.
Laplacian and Poisson learning have no random seeds and thus no standard deviation.
}
\label{tab:exp}
\scalebox{0.78}{
\begin{tabular}{@{}clllllll@{}}
\toprule
\multicolumn{2}{c}{\multirow{2}{*}{Methods}}                                                                      & \begin{tabular}[c]{@{}l@{}}Flickr\\ $n\approx 0.09\text{M}$\end{tabular} & \begin{tabular}[c]{@{}l@{}}Proteins\\ $n\approx 0.13\text{M}$\end{tabular} & \begin{tabular}[c]{@{}l@{}}Arxiv\\ $n\approx 0.17\text{M}$\end{tabular} & \begin{tabular}[c]{@{}l@{}}Reddit\\ $n\approx 0.23\text{M}$\end{tabular} & \begin{tabular}[c]{@{}l@{}}Yelp\\ $n\approx 0.72\text{M}$\end{tabular} & \begin{tabular}[c]{@{}l@{}}Products\\ $n\approx 2.45\text{M}$\end{tabular} \\ \cmidrule(l){3-8} 
\multicolumn{2}{c}{}                                                                                              & ACC (\%) $\uparrow$            & AUC (\%) $\uparrow$             & ACC (\%) $\uparrow$              & ACC (\%) $\uparrow$             & F1 (\%) $\uparrow$             & ACC (\%) $\uparrow$               \\ \midrule
\multicolumn{1}{c|}{\multirow{2}{*}{\begin{tabular}[c]{@{}c@{}}Graph-free\\ baseline\end{tabular}}} & MLP            & 46.78$\pm$0.28                 & 76.34$\pm$0.25                   & 55.54$\pm$0.15                  & 73.00$\pm$0.10                  & 59.58$\pm$0.33                 & 58.82$\pm$0.13                    \\
\multicolumn{1}{c|}{}                                                                            & KRR      & 46.59$\pm$0.14                 & 77.54$\pm$0.31                   & 56.35$\pm$0.23                  & 73.29$\pm$0.06                  & 60.97$\pm$0.12                 & 63.45$\pm$0.25                    \\ \midrule
\multicolumn{1}{c|}{\multirow{2}{*}{\begin{tabular}[c]{@{}c@{}}Graph-only\\ Propagation\end{tabular}}} & Laplacian      & 47.43                          & 78.58                            & 66.73                           & 92.52                            & 31.02                          & 76.64                             \\
\multicolumn{1}{c|}{}                                                                            & Poisson        & 42.21                          & 74.65                            & 48.84                           & 87.71                            & 21.64                        & 69.62                           \\ \midrule
\multicolumn{1}{c|}{\multirow{2}{*}{Two-stage}}                                                   & MLP+C\&S       & \third{52.83}$\pm$0.04          & 78.09$\pm$0.36                               & 70.36$\pm$0.12                  & 95.09$\pm$0.03                   & 57.37$\pm$0.11                              & 80.13$\pm$0.03                    \\
\multicolumn{1}{c|}{}                                                                            & KRR+C\&S       & 51.53$\pm$0.02                  & 79.23$\pm$0.25                               & 68.19$\pm$0.00                  & 93.26$\pm$0.00                   & 41.36$\pm$0.65                              & 79.35$\pm$0.04                    \\\midrule
\multicolumn{1}{c|}{\multirow{7}{*}{\begin{tabular}[c]{@{}c@{}}GNN/GT\\ baselines\end{tabular}}}    & GCN         & 49.23$\pm$0.30                 & 72.51$\pm$0.35                   & \third{71.74}$\pm$0.29                  & 93.34$\pm$0.02                  & 37.84$\pm$0.10                 & 75.64$\pm$0.21                    \\
\multicolumn{1}{c|}{}                                                                            & GraphSAGE      & \second{53.07$\pm$0.33}     & \first{82.40$\pm$0.20}            & 71.58$\pm$0.24                  & \third{95.88$\pm$0.08}           & \second{63.40$\pm$0.61}                              & 78.29$\pm$0.24                    \\
\multicolumn{1}{c|}{}                                                                            & GraphSAINT     & 51.03$\pm$0.23                 & 76.17$\pm$0.28                   & {70.56$\pm$0.22}          & \first{96.60}$\pm$0.14            & \first{65.30}$\pm$0.31          & \third{80.27}$\pm$0.26            \\
\multicolumn{1}{c|}{}                                                                            & NAGphormer     & {51.71}$\pm$0.23               & 73.61$\pm$0.33                   & 70.13$\pm$0.55                  & 93.58$\pm$0.05                   & 62.15$\pm$0.14                 & 73.55$\pm$0.21                    \\
\multicolumn{1}{c|}{}                                                                            & Polynormer     & 51.97$\pm$0.18                 & {78.97}$\pm$0.47           & \first{73.46}$\pm$0.16          & 94.13$\pm$0.03                   & 62.50$\pm$0.19                 & \first{83.82}$\pm$0.11            \\
\multicolumn{1}{c|}{}                                                                            & DIFFormer      & 51.09$\pm$0.12                 & \second{79.49}$\pm$0.44          & 69.86$\pm$0.25                  & 94.76$\pm$0.11                   & 60.45$\pm$0.21                 & 74.16$\pm$0.31                    \\\midrule
\multicolumn{1}{c|}{\multirow{2}{*}{\begin{tabular}[c]{@{}c@{}}\lapkm\\ baselines\end{tabular}}} & LapSVM$^2$  & 45.38$\pm$0.25                 & Timeout                          & Timeout                         & Timeout                          & Timeout                        & Timeout                           \\
\multicolumn{1}{c|}{}                                                                            & LapRLS-NyPCG   & 44.22$\pm$0.32                 & 61.66$\pm$0.17                   & 54.70$\pm$0.17                  & 71.26$\pm$0.13                   & 58.09$\pm$0.20                 & 59.01$\pm$0.21                    \\ \midrule
\multicolumn{1}{c|}{\multirow{4}{*}{\begin{tabular}[c]{@{}c@{}}\textbf{\myname{s}}\\ \textbf{(ours)}\end{tabular}}}& \myname-RLS    & {52.69}$\pm$0.04               & {79.22}$\pm$0.15           & 71.60$\pm$0.08                  & \second{95.90}$\pm$0.02          & 62.64$\pm$0.09                 & 79.98$\pm$0.09                     \\
\multicolumn{1}{c|}{}                                                                            & \myname-SVM    & {52.67}$\pm$0.03               & {79.08}$\pm$0.16                   & \second{71.75}$\pm$0.12          & 95.45$\pm$0.15                   & \third{63.02}$\pm$0.15         & \second{80.56}$\pm$0.16                    \\
\multicolumn{1}{c|}{}                                                                            & \myname-SVM$^2$& {52.83}$\pm$0.07               & \third{79.23}$\pm$0.36                   & 71.73$\pm$0.08                  & {95.80}$\pm$0.03                 & 62.85$\pm$0.12                 & {80.31}$\pm$0.11                    \\
\multicolumn{1}{c|}{}                                                                            & \myname-Log    & \first{53.39$\pm$0.08}          & 78.50$\pm$0.29                   & 71.64$\pm$0.13                  & 94.65$\pm$0.15                   & 62.91$\pm$0.02                 & 80.12$\pm$0.16                    \\ \bottomrule
\end{tabular}   
}
\end{table*}

\section{Experiments}\label{sec:exp}
We show that \myname substantially outperforms existing \lapkm baselines and is competitive with strong GNN and two-stage baselines on six large-scale benchmarks,
and analyze joint training versus post-hoc smoothing, the source of the gains, prior mismatch, inductive inference, and solver convergence.

\subsection{Experimental Setup}
We focus on the node classification tasks on large-scale graph to align with the prevalent application of GNNs.
Specifically, the datasets used in the experiments include the social media networks: Reddit \cite{hamilton2017inductive}, Flickr, Yelp \cite{ZengGraphSAINT2019},
and the open graph benchmarks (OGB) datasets: Proteins, Arxiv, and Products \cite{HuOpen2020},
which are prevalent in benchmarking GNNs in recent research.
We use the default splits provided by the datasets.
The processing details are provided in Appendix~\ref{app:sec:exp_details}.
To our knowledge, we are the first to benchmark \lapkm on these large-scale graph datasets for comparison with GNN baselines.

To highlight that \myname can support diverse loss functions,
we implement four instances: \myname-RLS with squared loss,
\myname-SVM($^2$) with (squared) hinge loss, and \myname-Log with Logistic loss.
For \lapkm baselines, we compare against
LapSVM$^2$ (squared hinge) \cite{MelacciLaplacian2011} and LapRLS-NyPCG \cite{LiApproximate2019}.
We set the number of Nystr\"om landmarks to the maximum that fits the memory and keeps the numerical convergence, and report the sensitivity to it in Figure~\ref{fig:nystrom_landmarks}.
As transductive graph-only baselines, we include Laplacian label propagation \cite{zhou2004learning} and Poisson learning \cite{CalderPoisson2020}.
To posit our method within the modern graph learning landscape,
we compare against the feature-side baselines, GNNs and graph Transformers (GTs),
GCN \cite{kipf2017semi}, GraphSAGE \cite{hamilton2017inductive}, GraphSAINT \cite{ZengGraphSAINT2019}, NAGphormer \cite{chen2023nagphormer}, DIFFormer \cite{DiFFormer}, Polynormer \cite{deng2024polynormer}.
For two-stage comparison, we include MLP+C\&S \cite{HuangCombining2020} on the multiclass datasets and validation-selected GraphSAGE.
See Appendix~\ref{app:sec:exp_details} for more details.

\begin{table}[t]
    \centering
    \small
    \begin{minipage}[t]{0.54\linewidth}
    \centering
    \caption{Peak memory (GB) and time (min) comparison. \myname is profiled with the SVM loss.}
    \label{lab:mem_time}
    \setlength{\tabcolsep}{3.5pt}
    \scalebox{0.88}{\begin{tabular}{@{}l r r @{\hspace{0.55em}} r r @{\hspace{0.55em}} r r@{}}
    \toprule
     & \multicolumn{2}{c}{Flickr} & \multicolumn{2}{c}{Yelp} & \multicolumn{2}{c}{Products} \\
    \cmidrule(lr){2-3}\cmidrule(lr){4-5}\cmidrule(l){6-7}
    Methods & Mem & Time & Mem & Time & Mem & Time \\
    \midrule
    LapSVM$^2$   & 6.3        & 338     & 14.3       & \bad{${>}$1440} & 20.3 & \bad{${>}$1440}\\
    LapRLS-NyPCG   & \bad{23.5} & \good{4}& \bad{21.3} & \good{5}        & {19.1}& \good{19}\\
    GraphSAGE      & 1.8       & 2       & 9.6         & 75              & 12.3  & 32\\
    LapTop     & \good{1.7} & 10      & \good{8.8} & 59              & \good{10.1} & 173\\
    Polynormer & 19.3       & 298     & 21.3       & 367             & \bad{22.1} & 443\\
    \bottomrule
    \end{tabular}}
    \end{minipage}%
    \hfill
    \begin{minipage}[t]{0.44\linewidth}
    \centering
    \caption{Inductive accuracy (\%). Test nodes and edges are unseen during training.}
    \label{tab:inductive}
    \setlength{\tabcolsep}{3pt}
    \scalebox{0.95}{\begin{tabular}{@{}llcc@{}}
    \toprule
    Test graph & Method & Products & Arxiv \\ \midrule
    \multirow{2}{*}{w/o} & Plain KRR & 58.82 & 56.35 \\
     & \myname & 65.02 & 57.43 \\ \midrule
    \multirow{3}{*}{w/} & Polynormer & 60.50 & 68.12 \\
     & KRR + smooth & 75.77 & 68.60 \\
     & \myname + smooth & \textbf{77.12} & \textbf{68.97} \\ \bottomrule
    \end{tabular}}
    \end{minipage}
\end{table}

\subsection{Results and Analysis}\label{sec:results}
\textbf{Benchmarking results.}
Table~\ref{tab:exp} summarizes the results.
\myname outperforms the \lapkm baselines by large margins on all datasets:
LapSVM$^2$ times out beyond Flickr due to its full-batch Newton steps,
and LapRLS-NyPCG scales further via Nystr\"om approximation but lags far behind, for reasons analyzed below.
Laplacian propagation, using the graph alone, exceeds several GNNs on Products,
but remains clearly behind \myname once node features become informative (e.g., by four points on Products).
With the expanded comparisons, \myname ranks within the top three on all six datasets.
On Products, Arxiv, and Reddit, it outperforms both C\&S variants, directly supporting the value of joint graph-regularized training over post-hoc smoothing.
On Flickr, \myname-Log achieves $53.39$, exceeding MLP+C\&S ($52.83$) and tuned GraphSAGE ($53.07$), while tuned GraphSAGE leads on Proteins.
The four loss variants stay within $1.3$ points of each other, highlighting the flexibility of the framework.
A gap remains to the linear graph Transformer Polynormer on Arxiv and Products, which we examine next.
To our knowledge, these are the first results that validate \lapkm{s} on modern large-scale benchmarks,
showing that a well-optimized full-expansion kernel model can compete with deep architectures and two-stage smoothing.
\myname also offers a distinctive accuracy--memory trade-off (Table~\ref{lab:mem_time}).
On Products, it achieves $80.56$ with $10.1$ GB, compared with $78.29$ and $12.3$ GB for tuned GraphSAGE and $83.82$ with $22.1$ GB for Polynormer.
GraphSAGE trains faster on Flickr and Products but slower on Yelp, while \myname remains $2.6$--$30\times$ faster than Polynormer on all three profiled datasets.
Among the \lapkm solvers, LapRLS-NyPCG is the fastest to train but requires expensive storage of $19$--$24$ GB.

\begin{figure}[t]
\centering
\includegraphics[width=0.62\linewidth]{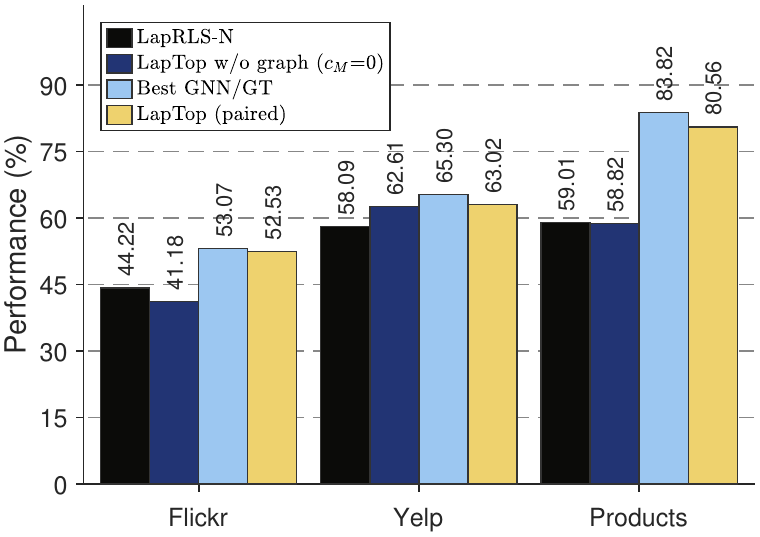}
\caption{Ablation for performance gains. Yelp reports F1; others report accuracy.}
\label{fig:ablation}
\end{figure}

\begin{figure}[t]
\centering
\subfigure[Flickr]{%
    \includegraphics[width=0.235\textwidth]{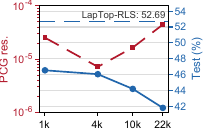}}\hfill
\subfigure[Products]{%
    \includegraphics[width=0.235\textwidth]{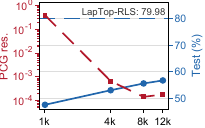}}\hfill
\subfigure[Flickr]{%
    \includegraphics[width=0.235\textwidth]{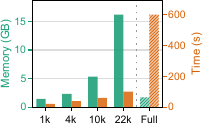}}\hfill
\subfigure[Products]{%
    \includegraphics[width=0.235\textwidth]{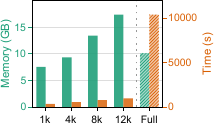}}
\caption{Nystr\"om landmark sensitivity for LapRLS-NyPCG: (a,b) accuracy and residual, (c,d) memory and time, all against the number of landmarks $s$. ``Full'' denotes the full representer expansion performance obtained by LapTop.
Accuracy references use \myname-RLS; full-model time and memory references use the \myname-SVM profiling in Table~\ref{lab:mem_time}.}
\label{fig:nystrom_landmarks}
\end{figure}

\paragraph{Where do the gains come from?}
\myname uses a fixed kernel representation and injects the graph only through the manifold regularizer.
We isolate the graph contribution by comparing \myname with its graph-free variant ($c_M=0$, i.e., plain KRR) in Figure~\ref{fig:ablation}.
On Products and Flickr, the manifold regularizer improves over plain KRR by $21.74$ and $11.35$ points, respectively,
closing most of the gap to the best GNN/GT baseline on Products and nearly all of it on Flickr.
The residual gap thus indicates the remaining headroom for learned representations and more flexible graph operators,
echoing the drift of the GNN literature towards decoupled propagation \cite{WuSimplifying2019,GasteigerPredict2018,HuangCombining2020}.
The full representer expansion is central to this gain.
LapRLS-NyPCG targets the same model as \myname-RLS but restricts the solution to the span of $s(\ll n)$ Nystr\"om landmarks.
On Products, this restricted model remains below plain KRR ($59.01\%$ vs.\ $63.45\%$).
Figure~\ref{fig:nystrom_landmarks} shows that more landmarks improve Products accuracy but leave a large gap to full expansion, whereas Flickr accuracy decreases despite small PCG residuals.
These residuals measure numerical accuracy within the approximate solver, not closeness to the full-expansion optimum.
Even an exact solution within the landmark subspace can differ from the full-model optimum because the subspace may omit useful graph-smooth components.
Retaining the full representer expansion \eqref{eq:lapkm_alpha} allows the graph prior to shape the predictor without this subspace restriction.
To verify that the observed accuracy gains correspond to better LapKM solutions, we re-evaluate each predictor pair on Flickr with a shared implementation of the LapKM objective $J=R+G+L$ using the same kernel and regularization strengths, where $R$, $G$, and $L$ denote the RKHS-norm, graph-regularization, and labeled-loss terms.
For squared hinge, \myname-SVM$^2$ attains $J=20.314$ versus $124.750$ for LapSVM$^2$ on the same full-expansion problem, and for squared loss, \myname-RLS attains $21.295$ versus $74.840$ for landmark-restricted LapRLS-NyPCG.


\paragraph{When the prior mismatches the graph.}
Yelp is such a case: the edges are friendships while the labels are reviewed business categories,
and adjacent label sets share an average Jaccard similarity of only $0.22$ \cite{zhao2023multilabel}, i.e., low homophily.
This mismatch is not a defect specific to \myname, but is shared by GNNs, \lapkm{s}, and Laplacian learning methods built on the global homophily assumption.
\myname degrades gracefully here: a small selected $c_M$ essentially recovers plain KRR ($+0.4$ points),
whereas GCN collapses far below plain KRR. The locality-aware GNNs such as GraphSAGE and GraphSAINT \cite{zeng2021shadow} stay above plain KRR.
Still, $c_M$ only scales the global propagation operator $(\rho\bfI+c_M\bfL)^{-1}$, so it can weaken the prior but not localize it, and heterophilic graphs remain a limitation of \myname.
Localizing the prior, e.g., Laplacians on sampled subgraphs in the spirit of \citet{zeng2021shadow}, is a natural future direction.


\paragraph{Inductive inference.}
We further train on the subgraph induced by training and validation nodes, and reveal test nodes and their edges only at inference.
\myname supports two inference modes:
graph-free prediction $f(\x^*)$ via the representer expansion,
and, when the test graph is available, a single $\bfu$-step on it initialized at $f(\x^*)$, which smooths the predictions without retraining.
As shown in Table~\ref{tab:inductive}, with access to the test graph, \myname outperforms Polynormer on both datasets,
by a large margin on Products, where Polynormer falls far below its transductive accuracy.
This may be attributed to the structural shift of the sales-rank split, which trains on popular products and tests on the long tail:
graph operators learned on the training subgraph transfer poorly, whereas the smoothing step involves no learned parameters and adapts to the revealed graph.
Applying the same smoothing to plain KRR also surpasses Polynormer on Products,
while the kernel predictor remains the stronger base both before and after smoothing.
Even without the test graph, \myname improves over plain KRR on Products,
indicating that part of the graph prior is distilled into the kernel predictor.

\begin{figure}[t]
\centering
\includegraphics[width=\linewidth]{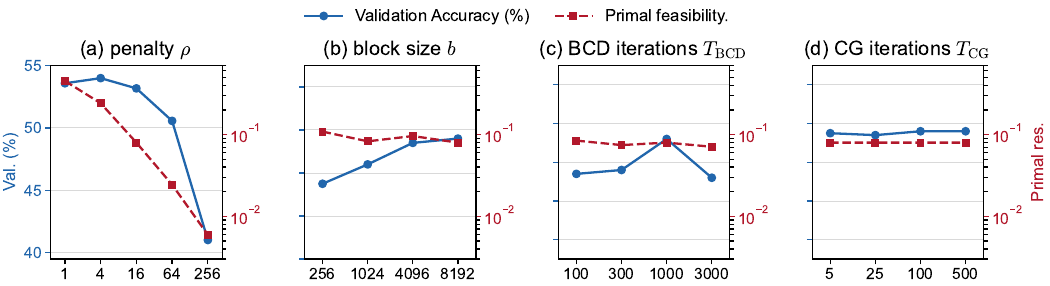}
\caption{Optimization sensitivity of \myname-Log on Flickr. The left axes show validation accuracy and the right axes show absolute mean primal residuals on a logarithmic scale. The rightmost panel sweeps the inner CG budget $T_{\mathrm{CG}}$.}
\label{fig:optimization_sensitivity}
\end{figure}

\paragraph{Solver sensitivity.}
Figure~\ref{fig:optimization_sensitivity} shows that $\rho\in[4,16]$ gives good validation performance.
A much larger value, $\rho=256$, produces a smaller feasibility residual but lowers validation accuracy to $41.03$, so feasibility error alone is not a useful selection criterion.
Validation accuracy is nearly unchanged across the tested block sizes and inner budgets, suggesting that practical search can focus on $c_L$ and $c_M$ rather than solver budgets.

\begin{figure}[t]
\centering
\subfigure[$\bfu$-step\label{fig:subprob_u}]{
    \includegraphics[width=0.2\textwidth]{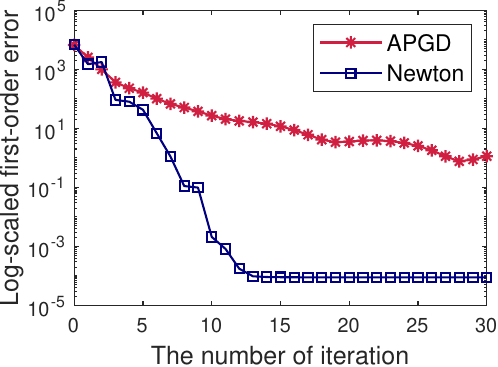}}
\subfigure[$\bfalpha$-step\label{fig:subprob_a}]{
    \includegraphics[width=0.2\textwidth]{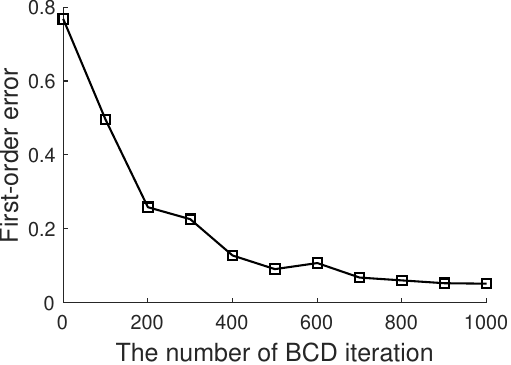}}
\subfigure[$\|\bfu-\K\bfalpha\|_1/n$\label{fig:residual_arxiv}]{
    \includegraphics[width=0.2\textwidth]{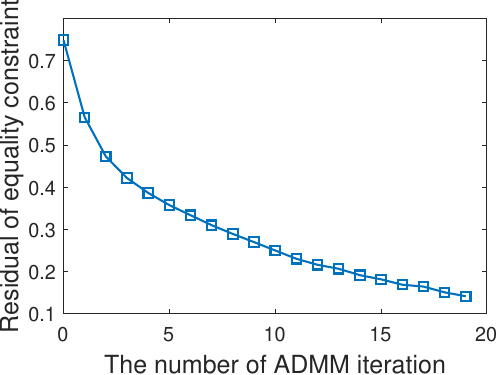}}
\subfigure[Objective and accuracy\label{fig:conv}]{
    \includegraphics[width=0.34\textwidth]{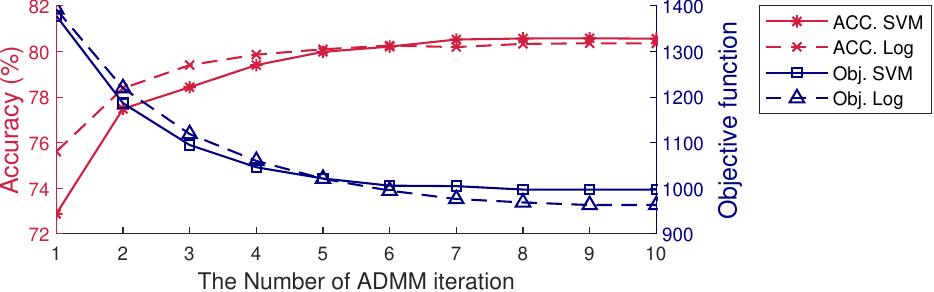}}
\caption{Convergence behavior of \myname. The subproblem convergence (a,b), the feasibility residual (c), and outer-loop convergence (d) are separately shown.}
\label{fig:optimization}
\end{figure}
\vspace{-10pt}

\paragraph{Convergence behavior.}
Figure~\ref{fig:optimization} summarizes the optimization dynamics of \myname.
For the $\bfu$-step with smooth losses, the inexact Newton method reaches a high-precision solution within about $15$ inner TCG steps in a single outer step,
while APGD converges relatively slowly but remains applicable to non-smooth losses (Figure~\ref{fig:subprob_u}).
For the $\bfalpha$-step, the KRR residual $\|\nabla\phi(\bfalpha)\|$ exhibits an overall descending trend,
albeit non-monotonically, since BCD monotonically decreases the potential $\phi$ rather than the residual itself (Figure~\ref{fig:subprob_a}).
The objective decreases monotonically and stabilizes within about ten ADMM iterations, with the accuracy saturating alongside (Figure~\ref{fig:conv}),
and the equality-constraint residual decreases stably throughout iterations (Figure~\ref{fig:residual_arxiv}).
Notably, the accuracy saturates while the residual is still mild, illustrating the practical effectiveness of finite inner budgets.
This empirical pattern suggests that finite-budget subproblem updates can provide sufficient progress for stable training. Establishing a formal connection to inexact ADMM would require verifying the corresponding subproblem-error conditions \cite{EcksteinBertsekas1992}.

%% file: src/6_concl.tex
\section{Conclusion and Future Work}
In this paper, we revisited Laplacian regularized kernel models (\lapkm{s}), the regularizer-side paradigm that has been overlooked for two decades.
We showed that its long-standing stagnation arises from an optimization gap:
the coupling of the kernel matrix and the graph Laplacian induces prohibitive computation and numerical instability.
The proposed \myname resolves this gap via a tailored ADMM framework with efficient subproblem solvers,
scaling \lapkm to million-node graphs with exact kernels and diverse loss functions.
\myname advances the regularizer-side paradigm by combining more accurate solutions to the \lapkm problem with low memory usage.
It substantially outperforms existing \lapkm solvers and achieves competitive accuracy against GNNs, graph Transformers, and two-stage baselines.
Ablations further show that graph regularization significantly improves predictive performance on homophilous graphs.
At the paradigm level, regularizer-side models offer graph-free inductive prediction, unlike label-side and feature-side approaches that require the graph at prediction time.
By making this paradigm practical at scale, \myname offers a theoretically grounded complement to deep graph learning.

The standard \lapkm relies on the homophily assumption, where the manifold regularization acts as a low-pass graph filter.
It may fail on heterophilous graphs, where connected nodes are potentially dissimilar and high-frequency signals are useful \cite{LuanRevisiting2022}.
Adaptive graph filters or localized graph smoothing within the label-smoothing subproblem are a promising direction \cite{zeng2021shadow}.
On the other hand, graph neural tangent kernels \cite{DuGraphNeural2019} inject the graph into the kernel itself, i.e., feature-side in kernel language,
whereas \lapkm keeps a generic kernel with an explicit, tunable graph term;
combining the two injection points is an interesting open problem.


%% file: src/appendix.tex
\renewcommand{\thetable}{A.\arabic{table}}
\renewcommand{\theequation}{A.\arabic{equation}}
\renewcommand{\thefigure}{A.\arabic{figure}}
\renewcommand{\thealgocf}{A.\arabic{algocf}}
\renewcommand{\thetheorem}{A.\arabic{theorem}}
\setcounter{table}{0}
\setcounter{equation}{0}
\setcounter{algocf}{0}

\section{Proximal operator of the loss function}\label{app:sec:prox}

\begin{tcolorbox}[title=\textbf{1. Hinge loss}]
The hinge function is defined as $f(x)=\max\{0,1-yx\}$ with $y\in\{-1,1\}$.
\begin{equation}
    \prox_{\gamma, f}(x)=\argmin_{u} \frac{1}{2\gamma}(u-x)^2+ \max\{0,1-yu\}. \label{eq:prox_hinge}
\end{equation}
Its proximal operator is:
\begin{equation}
    \prox_{\gamma, f}(x) = 
    \begin{cases}
        x,         & \text{If } xy\geq 1,\\
        y,         & \text{If } 1-\gamma \leq xy<1,\\
        \gamma y+x & \text{Otherwise}.
    \end{cases}
    \label{eq:prox_hinge_sol}
\end{equation}
\end{tcolorbox}
\begin{proof}
    First, consider the case $uy\geq1$, then $1-uy\leq0$, and the last term of \eqref{eq:prox_hinge} vanishes. In this case,
    \begin{equation}
        \prox_{\gamma, f}(x)=\argmin_u \frac{1}{2\gamma}(u-x)^2,\quad \sto uy\geq1.
    \end{equation}
    We can see $u=x$ is an inactive minimizer (i.e., the minimizer when we ignore the constraints).
    Therefore,
    if $xy\geq 1$, the solution $u=x$ satisfies $uy=xy\geq 1$.
    This proves the first case of \eqref{eq:prox_hinge_sol}.

    Second, consider $uy<1$, and \eqref{eq:prox_hinge} becomes
    \begin{equation}
        \min_{u}\frac{1}{2\gamma}(u-x)^2+1-uy,\quad\sto uy<1.
    \end{equation}
    Let the derivative be zero, we have the inactive minimizer $u=\gamma y+x$. This solution only holds for $uy<1$. To ensure this, we have:
    \begin{equation}
        uy=\gamma y^2+xy<1.
    \end{equation}
    That is, if $xy<1-\gamma y^2=1-\gamma$, we have $u=\gamma y+x$. The last line of \eqref{eq:prox_hinge_sol} is proven.
    
    Finally, the remaining scenario is $1-\gamma \leq xy<1$.
    If $y=1$, we have $1-\gamma\leq x<1$, then the problem becomes
    \begin{equation}
        \min_{u} \frac{1}{2\gamma}(u-x)^2+ \max\{0,1-u\}.
    \end{equation}
    The optimality condition is that there exists an $u^\star$ such that
    \begin{equation*}
        0\in\frac{1}{\gamma}(u^\star-x)+\partial(\max\{0,1-u^\star\})
        \Leftrightarrow -\frac{u^\star-x}{\gamma}\in\partial(\max\{0,1-u^\star\}).
    \end{equation*}
    Note that at $u=1$,
    the subgradient term is $\partial(\max\{0,1-u\})=[-1,0]$.
    On the other hand, by $1-\gamma\leq x<1$ we have
    \begin{equation*}
        -1\leq-\frac{1-x}{\gamma}<0
    \end{equation*}
    Meaning that $-(1-x)/\gamma$ belongs to $[-1,0)$, and further belongs to $[-1,0]$:
    \begin{equation}
        -\frac{1-x}{\gamma}\in\partial(\max\{0,1-u\}){\Large|}_{u=1}=[-1,0],
    \end{equation}
    i.e., the optimality is reached.
    So $u=1$ is the solution. Similarly, we can obtain $u=-1$ if $y=-1$ and $1-\gamma\leq -x<1$. Thus, the second line of \eqref{eq:prox_hinge_sol} is proved.
\end{proof}

\begin{tcolorbox}[title=\textbf{2. Squared hinge loss}]
The squared hinge loss is defined as $f(x)=\max\{0,1-yx\}^2/2$ with $y\in\{-1,1\}$.
Its proximal operator is:
\begin{equation}
    \prox_{\gamma, f}(x) = 
    \begin{cases}
        x,                          & \text{If } xy\geq 1,\\
        \frac{x+\gamma y}{1+\gamma} & \text{Otherwise}.
    \end{cases}
    \label{eq:prox_sqhinge_sol}
\end{equation}
\end{tcolorbox}
\begin{proof}
    The optimization problem is
    \begin{equation}
        \min_u \frac{1}{2\gamma}(u-x)^2 + \frac{1}{2}\max\{0, 1-yu\}^2.
    \end{equation}
    First, if $uy \ge 1$, the second term is zero. The problem becomes $\min_u \frac{1}{2\gamma}(u-x)^2$ s.t. $uy \ge 1$. The unconstrained minimizer is $u=x$. If $xy \ge 1$, then $u=x$ satisfies the constraint, so $u=x$ is the solution.

    Second, if $uy < 1$, the second term is $\frac{1}{2}(1-yu)^2$. The problem is unconstrained locally:
    \begin{equation}
        0 = \frac{1}{\gamma}(u-x) - y(1-yu) \iff u-x-\gamma y + \gamma u = 0,
    \end{equation}
    where we use $y^2=1$. The solution is $u = \frac{x+\gamma y}{1+\gamma}$.
    Checking the condition for this case:
    \begin{equation}
        uy = \frac{xy+\gamma}{1+\gamma} < 1 \iff xy < 1.
    \end{equation}
    Thus, when $xy < 1$, the solution is $\frac{x+\gamma y}{1+\gamma}$.
\end{proof}

\section{Solver details}\label{app:sec:solver}

\subsection{Newton-TCG for twice-differentiable losses}\label{app:sec:newton}
For twice-differentiable losses $\xi_y(\cdot)$ (e.g., the squared loss $\xi_{y}(u)=(u-y)^2/2$ and the Logistic loss $\xi_{y}(u)=\log(1+\exp(-yu))$),
we leverage the Hessian for Newton's method.
Let the objective function of \eqref{eq:u_step_prob} be $J(\bfu)$ and the $t$-th iterate be $\bfu_{k,t}$.
The Newton step $\s_t$ is given by minimizing the second-order Taylor expansion of $J(\bfu_{k,t})$:
\begin{equation}
    \s_t = \argmin_{\s} \frac12\s^\T\nabla^2 J(\bfu_{k,t})\s + \nabla J(\bfu_{k,t})^\top\s,\label{eq:newton_step}
\end{equation}
i.e., $\s_t=-\nabla^2J(\bfu_{k,t})^{-1}\nabla J(\bfu_{k,t})$, and the iterate is updated as $\bfu_{k,t+1}=\bfu_{k,t}+\s_t$.
Here,
\begin{align}
    \nabla^2J(\bfu_{k,t})=\B+\nabla^2\xi_{\y}(\bfu_{k,t}),\quad
    \nabla J(\bfu_{k,t})=\g(\bfu_{k,t})+\nabla\xi_{\y}(\bfu_{k,t}),
\end{align}
where
\begin{align}
    \B&:=\rho\bfI+c_M\bfL,\quad
    \g(\bfu_{k,t}):=\B\bfu_{k,t}-(\rho\K\bfalpha_k-\bflambda_k).\label{eq:model}
\end{align}
Note that the loss term is supported on the labeled nodes:
$[\nabla\xi_\y(\bfu)]_i = c_L\nabla\xi_{y_i}(u_i)$ if $\x_i$ is labeled and $0$ otherwise,
and $[\nabla^2\xi_\y(\bfu)]_{ii} = c_L\nabla^2\xi_{y_i}(u_i)$ if $\x_i$ is labeled and $0$ otherwise.

The exact Newton step involves the expensive matrix inversion $\nabla^2J(\bfu_{k,t})^{-1}$.
In addition, enforcing high precision in the early stages of optimization often leads to \emph{over-solving},
i.e., solving the inner subproblem to high precision when the current iterate is far from the optimum,
where a coarse approximate solution suffices for global convergence.
To address both issues, we adopt the truncated CG method (TCG) in Algorithm~\ref{alg:tcg}.
Specifically, for a linear system $\A\s=\bfb$,
TCG inherits the classical CG iterations but terminates when the following ratio-based condition is satisfied:
\begin{equation*}
    \frac{\|\A\s-\bfb\|_1}{\|\bfb\|_1} \leq \epsilon:=\min\{0.5,\|\bfb\|_1^{0.5}\},
\end{equation*}
where the threshold ratio $\epsilon$ is suggested by \cite{EisenstatChoosing1996},
which ensures sufficient accuracy of the approximate solution while avoiding over-solving.
The matrix-vector product $\nabla^2J(\bfu_{k,t})\p$ is efficient due to the sparsity of $\bfL$ and the diagonality of $\nabla^2\xi_{\y}(\bfu_{k,t})$,
yielding cheap TCG iterations.
Moreover, the Newton step with TCG is proven to achieve a superlinear convergence rate \cite{GalliStudy2022a}.

\begin{algorithm2e}[t]
    \caption{Truncated Conjugate Gradient (TCG)}
    \SetKwInOut{Input}{Input}
    \SetKwInOut{Output}{Output}

    \Input{Matrix $\A\in\bbR^{m\times m}$, right-hand side $\bfb\in\bbR^m$, iteration limitation $T_{\mathsf{CG}}$.}
    Define the threshold ratio $\epsilon:=\min\{0.5,\|\bfb\|_1^{0.5}\}$\;
    Initialize: $\s_0=\bm 0, \bfr_0\gets\bfb$, $\p_0\gets\bfr_0$\;

    \For{$t=0,\cdots,T_{\mathsf{CG}}-1$}{
        $\omega_t \gets (\bfr_t^\top\bfr_t)/(\p_t^\top\A\p_t)$\;
        $\s_{t+1} \gets \s_t + \omega_t\p_t$\;
        $\bfr_{t+1} \gets \bfr_t - \omega_t\A\p_t$\;
        \If{$\|\bfr_{t+1}\|_1\leq \epsilon\|\bfb\|_1$}{
            \textbf{return} $\s_{t+1}$\;
        }
        $\beta_t \gets (\bfr_{t+1}^\top\bfr_{t+1})/(\bfr_t^\top\bfr_t)$\;
        $\p_{t+1} \gets \bfr_{t+1} + \beta_t\p_t$\;
    }
    \textbf{return} $\s_{T_{\mathsf{CG}}}$\;
    \label{alg:tcg}
\end{algorithm2e}

\subsection{APGD for prox-friendly losses}\label{app:sec:apgd}
For non-smooth losses whose Hessian is ill-defined, the objective of \eqref{eq:u_step_prob} decomposes into a smooth part and a prox-friendly part:
\begin{equation*}
    \min_{\bfu} \underbrace{\frac{c_M}{2}\bfu^\T\bfL\bfu + \frac{\rho}{2}\left\|\bfu-\K\bfalpha^{k}+\frac{\bflambda^{k}} {\rho}\right\|^2}_{=:h(\bfu)\text{, smooth}} + \underbrace{\xi_\y(\bfu)}_{\text{prox-friendly}}.
\end{equation*}
Here, $h(\bfu)$ is quadratic and is $(c_M\sigma_{\max}(\bfL)+\rho)$-smooth,
where $\sigma_{\max}(\bfL)$ is the largest eigenvalue of $\bfL$.
This scenario includes nonsmooth losses, e.g., the hinge loss $\xi_y(u)=\max\{0,1-yu\}$ with $y\in\{-1,1\}$
and the squared hinge loss $\xi_y(u)=\max\{0,1-yu\}^2/2$.
We use the Accelerated Proximal Gradient Descent (APGD) method.
At iteration $t$, given the current point $\bfu_{k,t}$ and the previous point $\bfu_{k,t-1}$, we apply a FISTA-style update:
\begin{equation}
    \bfv_{k,t} = \bfu_{k,t} + \frac{\theta_{t}-1}{\theta_{t+1}}(\bfu_{k,t} - \bfu_{k,t-1}),\quad \bfu_{k,t+1} = \prox_{\eta, \xi_{\y}}\big(\bfv_{k,t} - \eta \nabla h(\bfv_{k,t})\big),
\end{equation}
where $\theta_{t}$ is the momentum parameter, typically updated as $\theta_{t+1} = (1+\sqrt{1+4\theta_{t}^2})/2$ with $\theta_0=1$,
and the step size is ideally $\eta = 1/(c_M\sigma_{\max}(\bfL)+\rho)$ according to the smoothness of $h(\cdot)$ \cite{LinAccelerated2020}.\footnote{In practice, since $\sigma_{\max}(\bfL)\leq 2$, we use $\eta = 1/(2c_M+\rho)$ to avoid computing the largest eigenvalue.}
The gradient $\nabla h(\bfv_{k,t})$ at the extrapolation point is given by \eqref{eq:model} directly.
Due to the separability of $\xi_\y(\cdot)$, the proximal operator decomposes into element-wise operations:
for the labeled data points,
$[\prox_{\eta, \xi_\y}(\z)]_i = \prox_{\eta c_L, \xi_{y_i}}(z_i) = \argmin_{u} \big( \frac{1}{2}(u - z_i)^2 + \eta c_L \xi_{y_i}(u) \big)$,
and $[\prox_{\eta, \xi_\y}(\z)]_i = z_i$ for unlabeled data.
The closed-form proximal operators for the hinge and squared hinge losses are derived in Appendix~\ref{app:sec:prox} and summarized in Table~\ref{app:tab:models}.

\subsection{Complexity comparison}\label{app:sec:compl}
\begin{table}[h]
    \centering
    \caption{Complexity of different \lapkm{s}. $b$ is the block size and $s$ is the number of Nystr\"om landmarks ($b\ll s\ll n$),
    and $T_{1}:=\max\{T_{\mathsf{NT}}T_{\mathsf{CG}},T_{\mathsf{APGD}}\}$.
    The operations of LapSVM$^2$ and LapRLS-NyPCG are reported per inner (P)CG iteration,
    while those of \myname are reported per outer ADMM iteration.
    }
    \scalebox{0.82}{\begin{tabular}{l|ll}
    \toprule
         Methods         & Space    & Operations per iteration \\\midrule
         LapSVM$^2$   & $n^2$      & $2n^2 + (n+E)$ \\
         LapRLS-NyPCG    & $s^2+ns$    & $2s^2 + ns + (n+E)$ \\
         \myname         & $n+b^2$  & $T_{1}(n+E)+T_{\mathsf{BCD}}(nb+T_{\mathsf{CG}}b^2)$\\
         \bottomrule
    \end{tabular}}
    \label{tab:compl}
\end{table}

\section{Experimental details} \label{app:sec:exp_details}

\subsection{Dataset}
The datasets used in the experiments are summarized in Table \ref{tab:dataset}.
We follow the node classification setting of GNN literature to classify the unlabeled data.
The information on the used datasets is as follows:

\begin{itemize}
    \item \textbf{Flickr}\footnote{\url{https://www.dgl.ai/dgl_docs/api/python/dgl.data.FlickrDataset}} \cite{ZengGraphSAINT2019}.
    It is a multi-class node classification dataset.
    Unlike typical social networks, each node represents an image uploaded to Flickr, and edges connect images that share common properties (e.g., same location, gallery, or tags).
    The node features are extracted from the images using visual descriptors (e.g., SIFT).

    \item \textbf{Proteins}\footnote{\url{https://ogb.stanford.edu/docs/nodeprop/\#ogbn-proteins}} \cite{HuOpen2020}.
    It is a multi-label protein-function prediction dataset on a protein--protein association network.
    Each node represents a protein, and edges indicate biologically meaningful associations (e.g., physical interactions, co-expression, or homology).
    The 8-dimensional node features are obtained by averaging the incident edge features.

    \item \textbf{Arxiv}\footnote{\url{https://ogb.stanford.edu/docs/nodeprop/\#ogbn-arxiv}} \cite{HuOpen2020}.
    It is a citation network dataset where nodes represent papers from the Computer Science category of arXiv, and edges represent citation relationships.
    The node features are 128-dimensional vectors obtained by averaging the Word2Vec embeddings of words in the paper's title and abstract.

    \item \textbf{Reddit}\footnote{\url{https://www.dgl.ai/dgl_docs/generated/dgl.data.RedditDataset.html}} \cite{hamilton2017inductive}.
    It is a multi-class node classification dataset collected from Reddit.
    Each node represents a post, and edges connect posts if the same user comments on both.
    The node features are derived from the post content (GloVe embeddings).

    \item \textbf{Yelp}\footnote{\url{https://www.dgl.ai/dgl_docs/generated/dgl.data.YelpDataset.html}} \cite{ZengGraphSAINT2019}.
    It is a multi-label node classification dataset.
    Each node represents a customer (user), and edges represent friendship relationships between users.
    The node features are extracted from the user's reviews and profile information.

    \item \textbf{Products}\footnote{\url{https://ogb.stanford.edu/docs/nodeprop/\#ogbn-products}} \cite{HuOpen2020}.
    It is a multi-class node classification dataset collected from Amazon.
    Each node represents a product, and edges represent the co-purchasing relationships.
    The node features are derived from the product descriptions using the bag-of-words model followed by Principal Component Analysis (PCA).
\end{itemize}


\begin{table}[t]
  \centering
  \caption{The statistics of datasets used in the experiments \cite{liu2022exact}.}
  \label{tab:dataset}
    \begin{tabular}{@{}llrrrrrr@{}}
    \toprule
    Dataset       & Task        & Nodes     & Edges      & Features & Classes & Label Rates & Metrics\\ \midrule
    Flickr        & multi-class & 89,250    & 449,878    & 500      & 7       & 50.00\%     & Accuracy\\
    Proteins      & multi-label & 132,534   & 39,561,252 & 8        & 112     & 65.00\%     & ROC-AUC\\
    Arxiv         & multi-class & 169,343   & 1,157,799  & 128      & 40      & 53.70\%     & Accuracy\\
    Reddit        & multi-class & 232,965   & 11,606,919 & 602      & 41      & 65.86\%     & Accuracy\\
    Yelp          & multi-label & 716,847   & 6,977,409  & 300      & 100     & 75.00\%     & F1-micro\\
    Products      & multi-class & 2,449,029 & 61,859,076 & 100      & 47      & 8.03\%      & Accuracy\\ \bottomrule
    \end{tabular}
\end{table}

\newcommand\mycommfont[1]{\footnotesize\itshape\textcolor{blue}{#1}}
\SetCommentSty{mycommfont}
\begin{algorithm2e}[t]
    \caption{\myname}
    \label{alg:laptop}
    
    \SetKwInOut{Input}{Input}
    \SetKwInOut{Output}{Output}
    
    \Input{Graph Laplacian $\bfL$, labels $\y$, kernel function $\calK(\cdot,\cdot)$, loss function $\xi_\y$, parameters $c_M,c_L,\rho>0$, block size $b$, iteration limitations $T_{\mathsf{admm}}$ and $T_{\mathsf{bcd}}$.}
    Initialize: $\bfalpha_0=\bm0,\bfu_0=\bm0,\bflambda_0=\bm0$, and the accumulator $\bfv\gets\bm0$ (which maintains $\bfv=\K\bfalpha$)\;

    \For{$k=0,\cdots,T_{\mathsf{admm}}$}{
        \tcp{$\bfu$-step: Laplacian regularized loss minimization}
        Update $\bfu_{k+1}$ by optimizing \eqref{eq:u_step_prob} via Newton or APGD\;
        Let $\q_k\gets \bfu_{k+1} + \bflambda_k/\rho$\;

        \tcp{$\bfalpha$-step: KRR subproblem}
        \For {$t=0,\cdots,T_{\mathsf{bcd}}$}{
            Randomly pick a block $\calB\in\{\calB_1,\cdots,\calB_{\lceil n/b \rceil}\}$\;
            $\A\gets\K_{\calB,\calB}+\bfI/\rho,~\e_{\calB}\gets\q_{\calB}-\bfv_{\calB}-\bfalpha_{\calB}/\rho$\;
            $\s\gets\texttt{TCG}(\A, \e_{\calB})$ via Algorithm~\ref{alg:tcg}\;
            Update $\bfalpha_{\calB} \gets \bfalpha_{\calB} + \s$, and the accumulator $\bfv \gets \bfv + \K_{:,\calB}\s$\;
        }

        \tcp{Update dual variable $\bflambda$}
        Update $\bflambda_{k+1} \gets \bflambda_{k} + \rho(\bfu_{k+1} - \bfv)$\;
    }
    \textbf{return} $\bfalpha$.
\end{algorithm2e}

\subsection{Kernels}
Three popular kernels, Gaussian, Matern-0.5, and Arc-cosine, are used in the experiments for their strong representation power \cite{ChoKernel2009,ChenDeep2020a}.
\begin{itemize}
    \item Gaussian kernel is defined as:
    \begin{equation}
        \calK(\x,\x') = \exp\left(-\frac{\|\x-\x'\|_2^2}{2\sigma^2}\right),\quad \sigma>0.
    \end{equation}
    The bandwidth $\sigma$ is set to the median of pairwise distances of (a subset of) training data, known as the median heuristic \cite{GarreauLarge2018}.
    \item Matern05 kernel is defined as:
    \begin{equation}
        \calK(\x,\x') = \exp\left(-\frac{\|\x-\x'\|_2}{\sigma}\right),\quad \sigma>0.
    \end{equation}
    This kernel is shown to have the same RKHS as the NTK of ReLU neural networks \cite{ChenDeep2020a}.
    The bandwidth is set by the same median heuristic.
    \item Arc-cosine kernels are closely related to infinite-width neural networks \cite{ChoKernel2009},
    and we use the zeroth-order version defined as:
    \begin{equation}
        \calK(\x,\x') = 1-\frac{1}{\pi}\arccos\left(\frac{\x^\top\x'}{\|\x\|_2\|\x'\|_2}\right).
    \end{equation}
\end{itemize}

\subsection{Implementation details}

The experiments were conducted using a single RTX 4090 GPU with 24GB memory.
The implementation of \myname is based on PyTorch and follows Algorithm~\ref{alg:laptop}.
We will release a minimal reproducible implementation upon publication.

We use the one-versus-rest strategy for multi-class datasets.
Especially, we transform the multi-class labels into binary labels for each class, i.e.,
the label matrix $\Y\in\{-1,1\}^{n\times \kappa}$,
where $\kappa$ is the number of classes, is defined as:
\begin{equation}
    Y_{ij} = 
    \begin{cases}
        1,  & \text{If node } i \text{ belongs to class } j,\\
        -1, & \text{Otherwise}.
    \end{cases}
\end{equation}
Then in model training, we train $\kappa$ predictors: $\{f_1,\cdots,f_\kappa\}$ in parallel, where $f_j$ is the predictor for class $j$.
Similarly, in the test phase, the final predicted label is the class with the largest prediction value:
\begin{equation*}
    \hat y = \argmax_{j\in[\kappa]} f_j(\x).
\end{equation*}
For the multi-label datasets Yelp and Proteins, we use the following label matrix:
\begin{equation}
    Y_{ij} = 
    \begin{cases}
        1,  & \text{If node } i \text{ has label } j,\\
        -1, & \text{Otherwise}.
    \end{cases}
\end{equation}
In the test phase, Yelp assigns label $j$ to node $i$ if $f_j(\x_i)>0$,
while Proteins is evaluated by ROC-AUC on the continuous scores $\{f_j(\x_i)\}$.

\subsection{Label-propagation baselines}
We report harmonic/Laplacian label propagation \cite{zhou2004learning} and Poisson learning \cite{CalderPoisson2020},
solved by conjugate gradient with residual tolerance $10^{-4}$.
Metrics match Table~\ref{tab:exp}: accuracy on Flickr, Arxiv, Reddit, and Products; mean ROC-AUC on Proteins; micro-F1 on Yelp.
On Products, Laplacian attains $76.64\%$ test accuracy overall,
$78.71\%$ on the $2{,}152{,}259$ test nodes connected to training labels and $3.62\%$ on the remaining $60{,}832$ disconnected nodes.
Validation scores (Laplacian~/~Poisson) are $47.22\%/42.16\%$ on Flickr, $92.53\%/87.63\%$ on Reddit, $83.77\%/78.91\%$ ROC-AUC on Proteins, and $30.99\%$ micro-F1 for Laplacian on Yelp.
On Arxiv, Laplacian/Poisson report test $66.73\%/48.84\%$, validation $68.34\%/54.44\%$, and training $100\%/78.48\%$.
On Products, Laplacian reports test $76.64\%$, validation $90.54\%$, and training $100\%$.

\subsection{Inductive inference protocol}\label{app:sec:inductive}
For the inductive evaluation in Table~\ref{tab:inductive},
all models are trained on the subgraph induced by the training and validation nodes,
and the test nodes together with their incident edges are revealed only at inference.
All hyperparameters are selected by the validation performance within the training subgraph,
and test labels are never used at any stage.
For the smoothing variants (KRR + smooth and \myname + smooth),
a single $\bfu$-step is performed on the revealed graph, initialized at the base predictor's scores,
with the smoothing hyperparameters ($c_L$, $c_M$, and the iteration budget) selected on validation as well;
the same smoothing step and selection protocol are applied to both base predictors.
Polynormer is trained on the same training subgraph without access to test nodes or edges;
at inference, it is evaluated on the revealed graph with its global phase enabled,
using the hyperparameters tuned on the validation split.

\subsection{Baselines, budgets, and profiling}\label{app:sec:baselines}
\paragraph{Baseline sources.}
Table~\ref{tab:exp} combines published benchmark results with our runs.
GCN on Yelp and GraphSAINT on Reddit are taken from their original papers.
The OGB GCN, GraphSAGE on Yelp, and Polynormer entries follow published benchmark results \cite{HuOpen2020,luo2024classic}, while the other default GNN/GT entries follow their official implementations and published configurations.
The validation-selected GraphSAGE entries on the other datasets and all MLP+C\&S and KRR+C\&S entries are our runs. These new baseline runs use the same raw node features and splits.
Standard C\&S is evaluated on the multiclass datasets; multi-label post-processing is considered separately as equivalent smoothing.

\paragraph{Paired graph-free variants.}
The graph-free variant ($c_M=0$, plain KRR) in Figure~\ref{fig:ablation} and Table~\ref{tab:inductive}
is paired with its \myname counterpart under the same kernel and the same hyperparameter search space:
\myname-SVM$^2$ on Flickr, and \myname-SVM on Yelp and Products.

\paragraph{Budgets and seeds.}
We set the number of Nystr\"om landmarks of LapRLS-NyPCG to the largest value that fits the GPU memory and keeps numerical convergence,
i.e., $s=22000$ on Flickr, Proteins, Arxiv, Reddit, and $s=12000$ for Yelp and Products.
The inner budgets of \myname are $T_{\mathsf{BCD}}=1000$ block updates per ADMM iteration and $T_{\mathsf{CG}}=25$ per linear solve.
All randomized results are averaged over $5$ independent seeds.
For \myname, $c_L,c_M$ are selected from $\{2^{i}:i=-5,-4,\cdots,10\}$ using approximately $20$ Bayesian trials with additional fixed configurations.
GraphSAGE uses a predefined $24$-configuration search over learning rate $\{0.01,0.003,0.001\}$, hidden width $\{128,256\}$, dropout $\{0.3,0.5\}$, and depth $\{2,3\}$, with validation selection over completed runs.
MLP uses eight configurations over hidden width $\{128,256\}$, learning rate $\{0.01,0.001\}$, and dropout $\{0.5,0.2\}$, with three layers.
KRR searches $\lambda\in\{10^{-4},10^{-3},10^{-2},10^{-1}\}$.
For multiclass C\&S, we search four correction/smoothing coefficient pairs $(\alpha_{\mathrm{corr}},\alpha_{\mathrm{smooth}})\in\{(1.0,0.8),(0.8,0.8),(0.5,0.8),(0.8,0.6)\}$ and three scales $\{20,\mathrm{auto},1\}$, giving $12$ configurations applied to the selected base predictor.
The correction and smoothing budgets are $50$ iterations each. All selections use validation performance only.

\paragraph{Profiling.}
Table~\ref{lab:mem_time} profiles \myname-SVM, tuned GraphSAGE, and Polynormer alongside the LapKM baselines.
Memory is the peak GPU memory during training, and time is the wall-clock time for training the selected configuration, excluding model selection.
Final GraphSAGE profiling uses the CUDA sampler.

\renewcommand{\arraystretch}{1.1}
\begin{table}[t]
    \centering
    \caption{Lookup table of \myname models in the experiments. Denote $\sigma(z)=1/(1+\exp(-z))$ the sigmoid function,
    and $\mathbb{I}_{(\cdot)}$ the indicator function that returns 1 if the condition holds and 0 otherwise.
    }
    \scalebox{0.8}{
    \begin{tabular}{l|lllll}
        \toprule
        Model           & Loss function & $\bfu$-step solver & $\nabla \xi_y$ & $\nabla^2\xi_y$ & $\prox_{\gamma,\xi_y}(z)$     \\ \midrule
        \myname-RLS     & $(u-y)^2/2$   & Newton/APGD        & $u-y$          & $1$             & $\frac{1}{1+\gamma}z + \frac{\gamma}{1+\gamma}y$ \\
        \myname-SVM     & $\max\{0,1-uy\}$     & APGD         & $-y\mathbb{I}_{yu<1}$ & Not applicable       & See \eqref{eq:prox_hinge_sol}  \\
        \myname-SVM$^2$ & $\max\{0,1-uy\}^2/2$ & Newton/APGD  & $-y\max\{0,1-uy\}$ & $\mathbb{I}_{yu<1}$ & See \eqref{eq:prox_sqhinge_sol} \\
        \myname-Log     & $\log(1+\exp(-uy))$  & Newton      &  $-y\sigma(-uy)$ & $\sigma(uy)\sigma(-uy)$ & Not prox-friendly \\
        \bottomrule
    \end{tabular}}
    \label{app:tab:models}
\end{table}

In the experiments, the four \myname models are summarized in Table \ref{app:tab:models}.
We fix $\rho=16$ in the main experiments.
Table~\ref{app:tab:para} shows the selected hyperparameters for the \myname models.

\begin{table}[h]
    \caption{The tuned hyperparameters for \myname.}
    \centering
    \scalebox{0.78}{\begin{tabular}{@{}clp{1.55cm}p{1.55cm}p{1.55cm}p{1.55cm}p{1.55cm}p{1.55cm}@{}}
    \toprule
    \multirow{2}{*}{Methods}                              & \multicolumn{1}{c}{\multirow{2}{*}{Parameters}} & \multicolumn{6}{c}{Datasets}                                      \\ \cmidrule(l){3-8}
                                                          & \multicolumn{1}{c}{}                            & Flickr   & Proteins & Arxiv  & Reddit & Yelp       & Products   \\ \midrule
    \multicolumn{1}{c|}{\multirow{5}{*}{\myname-RLS}}     & $c_L$                                           & 128      & 512      & 512    & 1024   & 1024       & 512        \\
    \multicolumn{1}{c|}{}                                 & $c_M$                                           & 16       & 32       & 4      & 64     & $2^{-5}$   & 128        \\
    \multicolumn{1}{c|}{}                                 & ADMM iter.                                      & 5        & 10       & 10     & 3      & 30         & 10         \\
    \multicolumn{1}{c|}{}                                 & Block size                                      & 1024     & 8192     & 4096   & 4096   & 8192       & 8192       \\
    \multicolumn{1}{c|}{}                                 & Kernel                                          & Gaussian & Matern05 & arccos & arccos & Matern05 & arccos \\ \midrule
    \multicolumn{1}{c|}{\multirow{5}{*}{\myname-SVM}}     & $c_L$                                           & 128      & 256      & 512    & 1024   & 1024       & 512        \\
    \multicolumn{1}{c|}{}                                 & $c_M$                                           & 16       & 16       & 4      & 64     & $2^{-5}$   & 128        \\
    \multicolumn{1}{c|}{}                                 & ADMM iter.                                      & 5        & 10       & 10     & 3      & 30         & 10         \\
    \multicolumn{1}{c|}{}                                 & Block size                                      & 1024     & 4096     & 4096   & 4096   & 8192       & 8192       \\
    \multicolumn{1}{c|}{}                                 & Kernel                                          & Gaussian & Matern05 & arccos & arccos & Matern05 & arccos     \\ \midrule
    \multicolumn{1}{c|}{\multirow{5}{*}{\myname-SVM$^2$}} & $c_L$                                           & 128      & 256      & 512    & 512    & 512        & 512        \\
    \multicolumn{1}{c|}{}                                 & $c_M$                                           & 16       & 16       & 4      & 64     & $2^{-5}$   & 64         \\
    \multicolumn{1}{c|}{}                                 & ADMM iter.                                      & 5        & 10       & 10     & 3      & 30         & 10         \\
    \multicolumn{1}{c|}{}                                 & Block size                                      & 1024     & 4096     & 4096   & 4096   & 8192       & 8192       \\
    \multicolumn{1}{c|}{}                                 & Kernel                                          & Gaussian & Matern05 & arccos & arccos & Matern05 & arccos     \\ \midrule
    \multicolumn{1}{c|}{\multirow{5}{*}{\myname-Log}}     & $c_L$                                           & 128      & 256      & 512    & 1024   & 1024       & 512        \\
    \multicolumn{1}{c|}{}                                 & $c_M$                                           & 16       & 16       & 4      & 128    & $2^{-5}$   & 32         \\
    \multicolumn{1}{c|}{}                                 & ADMM iter.                                      & 5        & 10       & 10     & 3      & 30         & 10         \\
    \multicolumn{1}{c|}{}                                 & Block size                                      & 8192     & 8192     & 4096   & 4096   & 8192       & 8192       \\
    \multicolumn{1}{c|}{}                                 & Kernel                                          & Gaussian & Matern05 & arccos & arccos & Matern05 & arccos     \\ \bottomrule
    \end{tabular}}\label{app:tab:para}
\end{table}

\paragraph{Kernel sensitivity.}
Using raw features, fixed $\lambda=10^{-3}$, and otherwise matched settings, graph regularization improves validation accuracy over plain KRR by $8.2$, $3.2$, and $2.7$ percentage points for Gaussian/RBF, Matern-0.5, and Arc-cos order-0 kernels, respectively. These consistent gains show that the benefit of graph regularization is not tied to a single kernel choice.


\FloatBarrier
\subsection{Extended discussion on convergence}\label{app:sec:conv_fig}
As shown in Figure~\ref{fig:conv},
the objective of \myname decreases monotonically during the ADMM iterations
and converges within 10 ADMM iterations on Products for both \myname-SVM and \myname-Log,
validating the effectiveness and numerical stability of the proposed optimization algorithm.

We further study the convergence of the two subproblems, taking \myname-RLS on Products as an example.
Figure~\ref{fig:subprob_u} compares APGD and Newton's method for the $\bfu$-step with a log-scaled y-axis.
It can be observed that APGD converges linearly as expected.
Note that for \myname-RLS, the $\bfu$-step subproblem \eqref{eq:u_step_prob} is quadratic,
so Newton's method converges in a single outer step;
the Newton curve in Figure~\ref{fig:subprob_u} reports the inner TCG iterations for solving this single Newton system,
which reaches a high-precision solution within 15 iterations.
Therefore, Newton's method is preferred for smooth loss functions.
Nevertheless, APGD has less per-iteration cost and is generic for various losses with linear convergence.
Figure~\ref{fig:subprob_a} shows the convergence of BCD with block size 8192.
In practice, we find that BCD almost converges within 800 block updates, i.e., roughly 3 passes (epochs) over all variables.